\documentclass{article} 
\usepackage{iclr2027_conference,times}

\usepackage{amsmath,amsfonts,bm}

\def\eqref#1{equation~\ref{#1}}

\def\1{\bm{1}}

\DeclareMathAlphabet{\mathsfit}{\encodingdefault}{\sfdefault}{m}{sl}
\SetMathAlphabet{\mathsfit}{bold}{\encodingdefault}{\sfdefault}{bx}{n}

\usepackage{hyperref}
\usepackage{url}
\usepackage{booktabs,multirow,threeparttable,siunitx}
\usepackage{colortbl}
\usepackage[dvipsnames,table]{xcolor}
\usepackage[most]{tcolorbox}   
\usepackage{enumitem}
\usepackage{array}
\usepackage{algorithm}
\usepackage{algpseudocode}
\usepackage{graphicx}
\usepackage{caption}
\usepackage{bbm}
\usepackage{subcaption}
\usepackage{adjustbox}
\tcbuselibrary{raster}

\usepackage{amsmath,amssymb,pifont}

\definecolor{pipaInk}{HTML}{374151}
\definecolor{pipaSilent}{HTML}{6B7280}
\definecolor{pipaAsk}{HTML}{2E6FB7}
\definecolor{pipaSuggest}{HTML}{C27C05}
\definecolor{pipaAct}{HTML}{C0392B}
\definecolor{pipaGood}{HTML}{15803D}

\newcommand{\act}[2]{{\ttfamily\color{#1}#2}}          
\newcommand{\aSilent}{\act{pipaSilent}{silent}}
\newcommand{\aAsk}{\act{pipaAsk}{ask}}
\newcommand{\aSuggest}{\act{pipaSuggest}{suggest}}
\newcommand{\aAct}{\act{pipaAct}{act}}

\tcbset{pipastep/.style={enhanced, arc=3pt, boxrule=0.5pt,
  colframe=#1!45, colback=#1!4, colbacktitle=#1!12, coltitle=#1!75!black,
  fonttitle=\sffamily\bfseries\footnotesize, fontupper=\footnotesize\raggedright,
  left=5pt, right=5pt, top=3pt, bottom=4pt, toptitle=2pt, bottomtitle=2pt}}

\definecolor{pipatint}{RGB}{237,244,240}
\definecolor{gaincol}{HTML}{1B7F4B}

\providecommand{\best}[1]{\textbf{#1}}
\providecommand{\kgm}{Knowledge Graph}
\newcommand{\std}[1]{{\scriptsize\color{gray}\,$\pm$#1}}
\newcommand{\gain}[1]{\,{\scriptsize\textcolor{gaincol}{$+$#1}}}

\title{PIPA: Profile-Inferred Personalization Adaptation for Proactive Agents}

\author{
Lam Nguyen\textsuperscript{1},
Huaze Tang\textsuperscript{1},
Yuanbo Tang\textsuperscript{1},
Keer Hu\textsuperscript{1},
Yang Li\textsuperscript{2},
Wenbo Ding\textsuperscript{1} \\
\textsuperscript{1}Tsinghua University \\
\textsuperscript{2}The Chinese University of Hong Kong, Shenzhen
}

\iclrfinalcopy 
\begin{document}

\maketitle

\begin{abstract}
Proactive agents must decide whether and how to assist before users
explicitly ask for help. This requires inferring \emph{how a particular user
tends to respond to assistance} from limited interaction history. We introduce
\textbf{PIPA} (Profile-Inferred Personalization Adaptation), which represents
each user through compact \emph{interaction skills} that pair recurring
contexts and intervention patterns with behavioral evidence of receptivity.
PIPA maintains a probabilistic belief over these preferences and uses
profile-conditioned simulation to choose among remaining silent, asking,
suggesting, or acting. Across three LLM backbones, PIPA improves proactive
timing, and on two of the three it substantially improves intention
prediction. The reconstructed profiles are user-specific and predictive of
held-out behavior: replacing a user's profile with another user's reduces
proactive-timing AUROC from $0.891$ to $0.492$.
Controlled ablations separately test the contributions of user-specific
representation, posterior uncertainty, and uncertainty-sensitive intervention
selection. In particular, we compare posterior sampling against a
compute-matched posterior-mean variant and isolate the effect of the
uncertainty penalty while holding the user representation and simulator fixed.
Attached to five agent harnesses on $\pi$-Bench, PIPA improves all $30$
harness--backbone--metric comparisons, with mean gains of $+3.55$ PROC and
$+3.79$ COMP.

\end{abstract}

\vspace{-10pt}
\section{Introduction}
\vspace{-10pt}

Large language model agents are increasingly expected to anticipate user needs
and provide assistance without an explicit request
\citep{tang2026proagentbench,yang2026fingertip,nathani2026pare}.
Unlike ordinary response personalization, proactive assistance requires the
agent to decide not only \emph{what} may help, but also \emph{whether and how}
a particular user wants it to intervene. A poor user model can therefore lead
to interruption, unnecessary assistance, or excessive initiative. Effective
proactivity requires learning how an individual tends to respond to assistance
from limited interaction history and anticipating their behavior in future
situations.

Existing personalized agents typically rely on retrieved histories,
long-context records, summarized memories, or explicit user profiles
\citep{salemi2024lamp,packer2023memgpt,zhao2025prefeval}.
Proactive systems additionally use personas, user simulators, or explicit
preference elicitation
\citep{kim2026propersim,sun2025training,li2026prefdisco}.
Naturally occurring interactions provide useful preference signals
\citep{shi2026wildfeedback}, but this evidence is sparse and uneven: a behavior
observed once should not carry the same confidence as one repeatedly confirmed.
Existing representations record what a user did or said, but not how strongly
each preference is supported, and so cannot tell the agent when it knows
enough to act. Appendix~\ref{app:related-work} discusses related work in full.

To address this problem, we introduce \underline{P}rofile-\underline{I}nferred
\underline{P}ersonalization \underline{A}daptation (\textbf{PIPA}), which
represents each user through a compact library of \emph{interaction skills}.
Whereas recent work extracts reusable skills from interaction experience to
improve task execution
\citep{liu2024skillact,yang2026autoskill,wang2026skillx,mi2026procmem},
PIPA uses skills to represent \emph{how a particular user prefers the agent to
behave} in recurring situations. Each skill pairs a context and intervention
pattern with behavior-grounded evidence of user receptivity, over which PIPA
maintains a probabilistic belief. At decision time, it samples plausible user
states, simulates how each would respond to candidate interventions
\citep{park2023generative,kim2026propersim,sun2025training}, and chooses among
remaining silent, asking, suggesting, or acting while penalizing actions whose
value is unstable across those states. Thin evidence therefore leads to lower
initiative, and stronger evidence licenses more.

We evaluate PIPA from user modeling to downstream proactive behavior.
Reconstructed profiles recover user-specific information on both $\pi$-Bench
\citep{zhang2026pibench} and KnowU-Bench \citep{chen2026knowubench} and remain
predictive of held-out behavior. Across three LLM backbones, PIPA improves
proactive timing and intention prediction on ProAgentBench
\citep{tang2026proagentbench}, with gains of up to $23.9$ macro-F1 points on
14-way intention classification. These gains depend on modeling the correct
individual: replacing the user's profile with another user's reduces
proactive-timing AUROC from $0.891$ to $0.492$, below the $0.752$ of
population-only modeling. User identity is also most informative precisely
when the current context is ambiguous.

Our results further show that personalization is not only a question of
recovering the correct user profile, but also of representing how strongly that
profile is supported by evidence. PIPA's probabilistic belief becomes more
concentrated as user observations accumulate and is better calibrated than
probabilities inferred from the same profile through the LLM alone.
We further isolate two distinct roles of uncertainty. First, posterior sampling
represents multiple user states that remain plausible under limited behavioral
evidence. Second, the intervention policy can explicitly penalize actions whose
predicted utility varies across those plausible states. We evaluate these
components separately using compute-matched ablations, so that additional
simulator calls are not confounded with access to posterior uncertainty.
Finally, PIPA is not tied to a particular agent architecture. Across five
heterogeneous agent harnesses and three LLM backbones on $\pi$-Bench, it
improves all $30$ evaluated harness--backbone--metric comparisons. Taken
together, these results support our broader view of personalized proactivity:
an agent should not merely remember a user, but construct a behavioral model
that can predict how that individual is likely to respond, quantify the
evidence behind that prediction, and use both to determine how much initiative
to take.

Our contributions are:
\vspace{-8pt}
\begin{itemize}
    \item \textbf{User modeling.}
    We introduce interaction skills as a compact, behavior-grounded
    representation of individual users. Rather than describing users only
    through static attributes or textual summaries, PIPA models recurring
    situations together with evidence about how each user responds to different
    forms of assistance. This provides a user model that is directly testable
    against future behavior and naturally expresses uncertainty when evidence
    is sparse.

    \item \textbf{Uncertainty-aware personalized initiative.}
    We show how a learned user model can directly shape an agent's intervention
    policy. PIPA combines probabilistic preference estimation with
    profile-conditioned user simulation to decide not only what assistance may
    be useful, but also whether the agent should remain silent, ask, suggest,
    or act. Because a wrong intervention costs interruption, unnecessary
    assistance, and loss of user control, PIPA propagates uncertainty from the
    user model into intervention selection and behaves more conservatively when
    evidence about the user is insufficient. This extends personalization from
    adapting generated content to adapting the level of agent initiative.

    \item \textbf{End-to-end empirical validation.}
    We evaluate PIPA from profile reconstruction and held-out behavior
    prediction to proactive timing, intention prediction, cold-start
    adaptation, uncertainty calibration, and transfer across heterogeneous
    agent harnesses. The results show that performance depends on modeling the
    correct individual, that calibrated uncertainty improves intervention
    decisions, and that the learned personalization layer transfers across
    multiple LLM backbones and agent architectures.
\end{itemize}

\vspace{-6pt}
\section{PIPA: Profile-Inferred Personalization Adaptation}
\label{sec:method}

\vspace{-8pt}
\subsection{Overview}
\vspace{-8pt}
At interaction step $t$, the agent observes the current context $x_{u,t}$ and
user history
\[
H_{u,t}
=
\{(x_{u,\tau},a_{u,\tau},y_{u,\tau})\}_{\tau<t},
\]
where $a_{u,\tau}$ is the previous intervention and $y_{u,\tau}$ is observed
behavioral feedback. The agent selects
\[
a_{u,t}\in
\mathcal A=
\{\texttt{silent},\texttt{ask},\texttt{suggest},\texttt{act}\}.
\]

Because user receptivity is latent and only partially observed, PIPA represents
the user through interaction skills and maintains uncertainty over the
preferences encoded by them. At decision time, it simulates plausible user
responses to candidate interventions and selects an action according to both
expected utility and uncertainty:
\[
H_{u,t}
\rightarrow
\mathcal S_{u,t}
\rightarrow
B_{u,t}
\rightarrow
\text{User Simulation}
\rightarrow
a_{u,t}^{\star}.
\]
Here, $\mathcal S_{u,t}$ denotes the interaction-skill library and $B_{u,t}$
the current probabilistic user belief.

\subsection{Interaction Skills}
\label{sec:skills}
\vspace{-8pt}
PIPA converts interaction history into a compact library
$\mathcal S_{u,t}=\{s_{u,1},\ldots,s_{u,J}\}$, where
\begin{equation}
s_{u,j}
=
\left(
c_j,\rho_j,
\{\alpha_{u,j,a},\beta_{u,j,a}\}_{a\in\mathcal A}
\right).
\label{eq:skill}
\end{equation}
Here, $c_j$ denotes a recurring behavioral context, $\rho_j$ summarizes the
interaction pattern, and $(\alpha_{u,j,a},\beta_{u,j,a})$ stores evidence
about receptivity to intervention $a$.

Unlike a descriptive user profile, an interaction skill captures
\emph{how the user prefers the agent to behave} in a recurring situation,
e.g., welcoming suggestions after repeated errors or preferring confirmation
before external actions. We separate semantic abstraction from preference
estimation: an LLM identifies recurring contexts and interaction patterns,
while receptivity is estimated only from observed behavioral evidence.
Unlabeled histories can therefore initialize the semantic structure of the
profile without being treated as preference labels
(Appendix~\ref{app:unlabeled-profile}).
At each decision, only skills relevant to the current context are retrieved.
Construction, retrieval, and update details are given in
Appendix~\ref{app:method-details}.

\begin{figure*}[t]
    \centering
    \includegraphics[width=\textwidth]{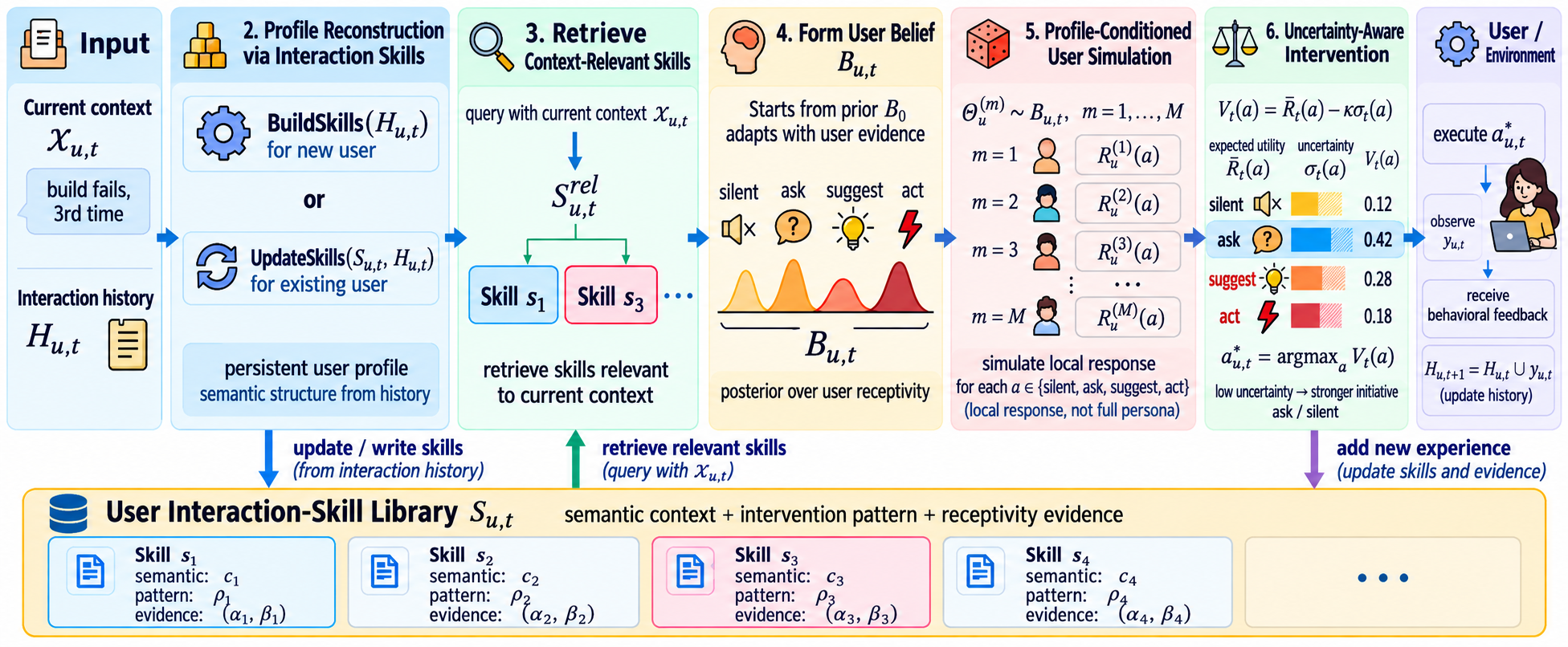}
    \caption{
    \textbf{Overview of PIPA.}
    Given the current context $x_{u,t}$ and interaction history $H_{u,t}$,
    PIPA reconstructs or updates a persistent user profile as an
    interaction-skill library $\mathcal S_{u,t}$, retrieves the
    context-relevant subset $\mathcal S^{\mathrm{rel}}_{u,t}$, and forms a
    probabilistic belief $B_{u,t}$ over user receptivity.
    It then samples plausible user states, performs profile-conditioned
    simulation for candidate interventions, and selects
    $a^\star_{u,t}$ using expected utility penalized by uncertainty.
    After execution, behavioral feedback $y_{u,t}$ updates the interaction
    history, posterior belief, and skill library for future decisions.
    }
    \label{fig:pipa-overview}
\end{figure*}

\subsection{Bayesian User Adaptation}
\label{sec:bayesian}
\vspace{-8pt}
For each relevant skill $j$ and intervention $a$, PIPA models user receptivity
$\theta_{u,j,a}\in[0,1]$ with a Beta--Bernoulli belief:
\begin{equation}
\theta_{u,j,a}\mid H_{u,t}
\sim
\mathrm{Beta}
\left(
\alpha^{(0)}_{j,a}+n^{+}_{u,j,a},
\;
\beta^{(0)}_{j,a}+n^{-}_{u,j,a}
\right),
\label{eq:posterior}
\end{equation}
where $(\alpha^{(0)},\beta^{(0)})$ are population-level priors and
$(n^{+},n^{-})$ summarize positive and negative behavioral evidence.

The posterior provides both an estimate of the user's preference and the
uncertainty in that estimate. Population priors support cold start, while
user-specific evidence progressively shifts and concentrates the belief as
more interactions are observed.

\subsection{Profile-Conditioned User Simulation}
\label{sec:simulation}
Given the relevant skills $\mathcal S^{\mathrm{rel}}_{u,t}$, PIPA follows
posterior-sampling approaches to decision making under uncertainty
\citep{daniel2018tutorial,guez2012efficient} and samples plausible user states
\vspace{-6pt}
\begin{equation}
\Theta_u^{(m)}\sim B_{u,t},
\qquad m=1,\ldots,M,
\label{eq:user-samples}
\end{equation}
and evaluates each candidate intervention through a local,
profile-conditioned simulation:
\vspace{-8pt}
\begin{equation}
R_t^{(m)}(a)
=
\mathbb E
\left[
r_t
\mid
x_{u,t},
a,
\Theta_u^{(m)},
\mathcal S^{\mathrm{rel}}_{u,t}
\right].
\label{eq:sim-reward}
\end{equation}
The simulator predicts the user's response to the current intervention rather
than attempting to model a complete human persona. The sampled state
$\Theta^{(m)}_u$, the reward $r_t$, and the values of $M$ and $\kappa$ are
specified in Appendix~\ref{app:simulation} and
Table~\ref{tab:implementation-config}.
PIPA selects
\vspace{-8pt}
\begin{equation}
a_{u,t}^{\star}
=
\arg\max_{a\in\mathcal A}
\left[
\frac{1}{M}\sum_{m=1}^{M}R_t^{(m)}(a)
-
\kappa\,
\operatorname{Std}_{m}
\left[R_t^{(m)}(a)\right]
\right],
\label{eq:risk-policy}
\end{equation}
a mean--variance criterion \citep{markowitz1952modern}, where $\kappa$
controls sensitivity to uncertainty. The first term favors interventions with
high expected utility, while the second penalizes actions whose predicted
utility is unstable across plausible user states. Importantly,
Equation~\ref{eq:risk-policy} does not impose an explicit commitment ordering
over actions: the same coefficient $\kappa$ is applied to every candidate. Any
tendency toward lower-commitment behavior under uncertainty arises through the
predicted task benefit, interruption cost, and autonomy cost of the candidate
interventions. We therefore treat this behavior as an empirical property to be
measured rather than one guaranteed by the form of the objective.

\section{Experimental Setup}
\label{sec:experiments}
\vspace{-10pt}
We evaluate whether PIPA
\textbf{(RQ1)} learns user-specific representations predictive of future behavior,
\textbf{(RQ2)} improves proactive assistance under limited or ambiguous evidence,
and \textbf{(RQ3)} benefits from uncertainty-aware intervention.

\vspace{-10pt}
\paragraph{Benchmarks and protocol.}
We evaluate on three complementary benchmarks:
\textbf{ProAgentBench} \citep{tang2026proagentbench} for proactive timing,
intention prediction, and personalized suggestions;
\textbf{$\pi$-Bench} \citep{zhang2026pibench} for profile reconstruction and
transfer across agent harnesses; and
\textbf{KnowU-Bench} \citep{chen2026knowubench} for independent profile recovery.
Following PARE \citep{nathani2026pare}, interactions are processed
chronologically: only past behavior is available at each decision, while later
interactions are held out for evaluation. We vary observed history to study
cold-start adaptation. Dataset and split details are in
Appendix~\ref{app:benchmark-details}.

\vspace{-10pt}
\paragraph{Models and baselines.}
We evaluate Qwen3.7-Plus, DeepSeek-V4-Flash, and GPT-4o-mini.
Baselines include ReAct \citep{yao2022react},
RAG \citep{lewis2020rag},
Long-Context (full history) \citep{wu2024longmemeval},
MemGPT \citep{packer2023memgpt}, and a structured knowledge-graph memory
baseline following \citet{hogan2021knowledgegraphs}.
We further test population-only and shuffled profiles, PIPA-Mean, and
PIPA with $\kappa=0$. Details are provided in
Appendix~\ref{app:experiments-implementation-details}.

\vspace{-10pt}
\paragraph{Metrics and evaluation.}
We evaluate profile recovery and held-out behavioral prediction for user
modeling; AUROC, AUPRC, F1, FAR, ECE \citep{guo2017calibration}, and accuracy
for proactive timing; and macro classification metrics and SemanticPass@$k$
for intention prediction and suggestion generation, respectively.
Semantic outputs are evaluated by Claude Sonnet~5 using a fixed
LLM-as-a-judge rubric \citep{zheng2023judging}; directly observable outcomes
use ground-truth labels. Metric definitions and the judge prompt are given in
Appendices~\ref{app:metrics} and~\ref{app:suggestion-judge}.

\section{Results}
\label{sec:results}
\vspace{-10pt}
\subsection{PIPA Learns User-Specific Behavioral Profiles}
\label{sec:results-profile}
\begin{figure*}[t]
    \centering
    \begin{subfigure}[b]{0.52\textwidth}
        \centering
        \includegraphics[width=\linewidth]{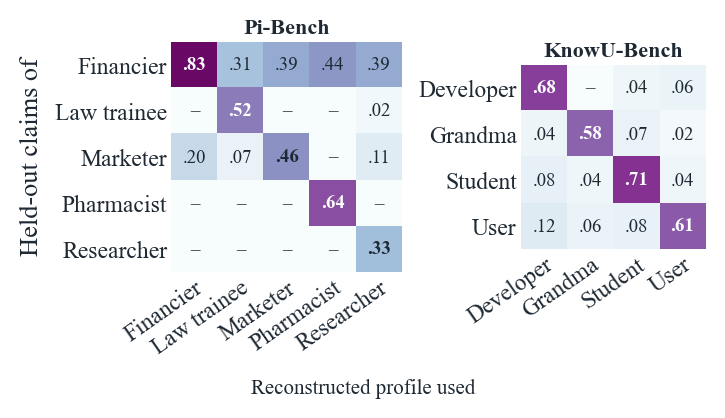}
        \caption{Profile reconstruction.}
        \label{fig:profile_recovery}
    \end{subfigure}
    \hfill
    \begin{subfigure}[b]{0.46\textwidth}
        \centering
        \includegraphics[width=\linewidth]{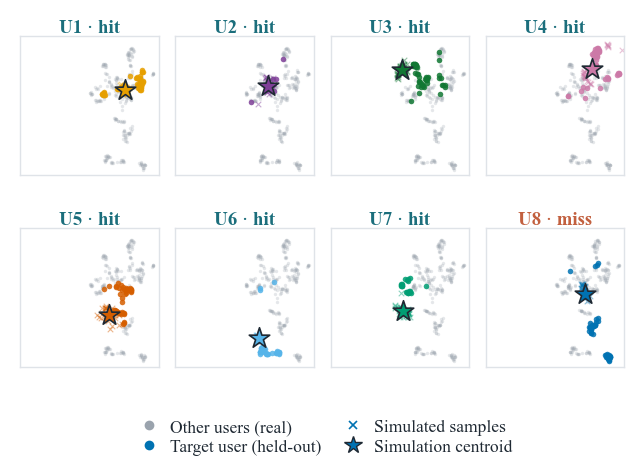}
        \caption{Profile-conditioned user simulation.}
        \label{fig:user_simulation_main}
    \end{subfigure}
    \vspace{-1mm}
    \caption{
    \textbf{From profile reconstruction to user simulation.}
    \textbf{(a)} Fraction of each user's held-out claims (row) recovered by
    each reconstructed profile (column). The corresponding-user profile is the
    row maximum for every user on both $\pi$-Bench and KnowU-Bench.
    \textbf{(b)} Profile-conditioned predictions compared with the target
    user's held-out behavior. Hit/miss is computed in the original 1024-D
    embedding space; the 2-D UMAP projection \citep{mcinnes2018umap} is shown
    for visualization only.
    }
    \label{fig:profile_to_simulation}
\end{figure*}

\vspace{-10pt}
We first ask whether PIPA learns information that is specific to an
individual user and remains predictive of future behavior.
Figure~\ref{fig:profile_to_simulation} evaluates both properties. For profile
reconstruction, the corresponding user's profile achieves the highest held-out
claim recovery for all $5/5$ users on $\pi$-Bench and all $4/4$ users on
KnowU-Bench ($p=3.2\times10^{-4}$ and $p=3.9\times10^{-3}$, the probability
that every row maximum falls on the diagonal by chance). This diagonal
structure indicates that the reconstructed profiles preserve
individual-specific information rather than only generic population
regularities. The learned representation also remains predictive beyond the
claims used to evaluate reconstruction. Using only the observed user history,
PIPA's profile-conditioned behavioral predictions identify the correct user's
held-out behavioral distribution for $4/8$ users
(randomly choose from ProAgentBench and KnowU-Bench) in the original 1024-D embedding
space, against a chance level of $1/8$ (one-sided binomial test,
$p\approx0.011$). Together, these results show that interaction skills contain
user-specific information that remains predictive of held-out behavior.

\subsection{PIPA Improves When and What Assistance to Provide}
\label{sec:results-assistance}
\begin{figure*}[t]
    \centering
    \includegraphics[width=0.8\textwidth]{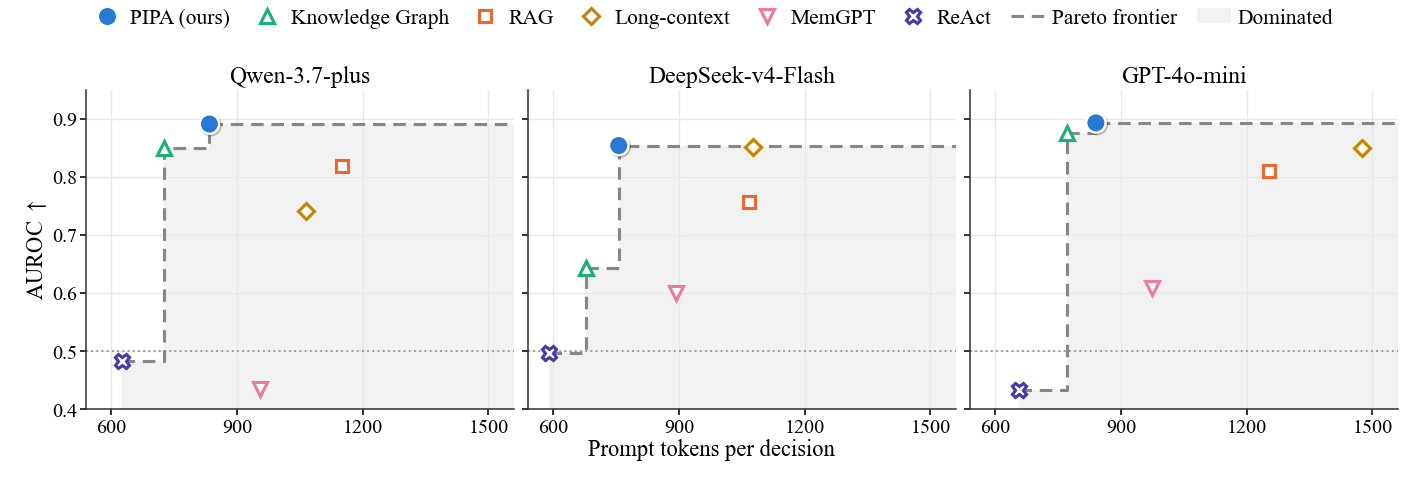}
    \caption{\textbf{Cost--quality trade-off.}
    Prompt tokens per decision vs.\ proactive-timing AUROC on three backbones;
    the shaded region is Pareto-dominated.
    PIPA lies on the frontier and attains the highest AUROC on every backbone.
    Cheaper methods (ReAct, Knowledge Graph) trade away accuracy, while
    Long-Context comes close to PIPA only at 1.4--1.8$\times$ its token cost,
    so PIPA's gains do not come from a larger context budget.}
    \label{fig:cost_quality}
\end{figure*}

\vspace{-8pt}
\paragraph{When to intervene.}
Table~\ref{tab:combined} evaluates proactive timing on ProAgentBench. Across
Qwen3.7-Plus, DeepSeek-V4-Flash, and GPT-4o-mini, PIPA achieves the highest
AUROC ($0.891/0.854/0.910$), AUPRC ($0.885/0.840/0.910$), F1
($0.821/0.898/0.812$), and accuracy ($0.793/0.886/0.798$), and the lowest ECE
on all three backbones. These gains do not come from intervening
indiscriminately. PIPA's FARs are $0.296/0.145/0.200$: the lowest with
Qwen3.7-Plus, close to the lowest with DeepSeek-V4-Flash, and tied for the
lowest with GPT-4o-mini. Personalized user modeling therefore improves both
the recognition of useful assistance opportunities and restraint when
intervention is unwanted. Nor are the gains bought with a larger context
budget: PIPA lies on the cost--quality Pareto frontier on every backbone
(Figure~\ref{fig:cost_quality}).

\begin{table*}[t]
\centering
\footnotesize
\setlength{\tabcolsep}{4pt}
\caption{
\textbf{Proactive timing on ProAgentBench.}
Results are evaluated over $904$ decisions from $17$ users.
AUROC and AUPRC use the continuous non-silent-versus-silent score in
Equation~\ref{eq:intervention-margin}. ECE uses a leave-one-user-out calibrated
probability, and F1/FAR/accuracy use a threshold selected exclusively from the
corresponding non-held-out calibration users
(Appendix~\ref{app:timing-score}).
}
\label{tab:combined}
\begin{tabular}{@{}c l c c c c c c@{}}
\toprule
& & \multicolumn{2}{c}{\textbf{Ranking}}
& \multicolumn{4}{c}{\textbf{Decision}} \\
\cmidrule(lr){3-4}\cmidrule(lr){5-8}
Backbone & Method
& AUROC & AUPRC
& F1 & FAR & ECE & Acc \\
\midrule

\multirow{6}{*}{\textbf{Qwen3.7-Plus}}
 & RAG                 & 0.819 & 0.844 & 0.603 & 0.457 & 0.115 & 0.571 \\
 & ReAct               & 0.484 & 0.531 & 0.677 & 0.998 & 0.422 & 0.512 \\
 & Long-Context        & 0.742 & 0.725 & 0.786 & 0.433 & 0.153 & 0.738 \\
 & MemGPT              & 0.436 & 0.535 & 0.721 & 0.939 & 0.460 & 0.575 \\
 & \kgm                & 0.849 & 0.873 & 0.754 & 0.411 & 0.137 & 0.710 \\
\cmidrule(l){2-8}
 & \textbf{PIPA (ours)}
 & \best{0.891} & \best{0.885}
 & \best{0.821} & \best{0.296}
 & \best{0.095} & \best{0.793} \\
\midrule

\multirow{6}{*}{\textbf{DeepSeek-V4-Flash}}
 & RAG                 & 0.757 & 0.811 & 0.585 & 0.628 & 0.401 & 0.512 \\
 & ReAct               & 0.497 & 0.636 & 0.708 & 0.998 & 0.437 & 0.549 \\
 & Long-Context        & 0.852 & 0.811 & 0.860 & \best{0.120} & 0.393 & 0.852 \\
 & MemGPT              & 0.601 & 0.606 & 0.708 & 1.000 & 0.398 & 0.548 \\
 & \kgm                & 0.643 & 0.629 & 0.689 & 0.714 & 0.375 & 0.587 \\
\cmidrule(l){2-8}
 & \textbf{PIPA (ours)}
 & \best{0.854} & \best{0.840}
 & \best{0.898} & 0.145
 & \best{0.344} & \best{0.886} \\
\midrule

\multirow{6}{*}{\textbf{GPT-4o-mini}}
 & RAG                 & 0.893 & 0.894 & 0.807 & 0.284 & 0.142 & 0.781 \\
 & ReAct               & 0.429 & 0.691 & 0.610 & 0.908 & 0.399 & 0.521 \\
 & Long-Context        & 0.776 & 0.747 & 0.801 & 0.531 & 0.118 & 0.739 \\
 & MemGPT              & 0.409 & 0.509 & 0.708 & 1.000 & 0.475 & 0.548 \\
 & \kgm                & 0.875 & 0.894 & 0.784 & \best{0.200} & 0.134 & 0.773 \\
\cmidrule(l){2-8}
 & \textbf{PIPA (ours)}
 & \best{0.910} & \best{0.910}
 & \best{0.812} & \best{0.200}
 & \best{0.049} & \best{0.798} \\
\bottomrule
\end{tabular}
\end{table*}

\vspace{-10pt}
\paragraph{What assistance to provide.}
Personalized proactivity also requires predicting what form of assistance the
user is likely to want. Table~\ref{tab:intent-sugg} evaluates 14-way intention
classification and personalized suggestion generation. PIPA substantially
improves intention prediction with Qwen3.7-Plus (macro-F1 $27.0\rightarrow40.8$)
and DeepSeek-V4-Flash ($21.6\rightarrow45.5$); these gains, and the
corresponding gains in macro-precision and accuracy, all exceed $2\sigma$.
With GPT-4o-mini the difference ($22.1$ versus $20.4$) is within noise, so we
do not claim an improvement for that backbone. For free-form suggestions,
PIPA attains the highest mean SemanticPass@$3$ on all three backbones and the
highest mean SemanticPass@$1$ on two of three, but none of these gaps exceeds
$2\sigma$; we therefore regard suggestion quality as comparable to the
strongest baseline rather than improved. The learned user representation thus
clearly supports deciding \emph{when} to assist and predicting what the user
intends, whereas gains on open-ended suggestion generation are not yet
distinguishable from the strongest baselines.


\begin{table*}[t]
\centering
\footnotesize
\setlength{\tabcolsep}{4.5pt}
\caption{%
\textbf{Intention classification and personalized suggestion quality.}
\emph{Intention}: 14-class classification, 17 users.
\emph{Suggestion}: SemanticPass@$1$/@$3$, judged by Claude Sonnet~5 under a
fixed rubric shared across methods and backbones
(Appendix~\ref{app:suggestion-judge}).
Percentages, mean\,$\pm$\,std over 5 seeds; the std reflects seed variation
only and, given 17 users per corpus, understates user-level uncertainty.
\textbf{Bold}: best mean per backbone and metric. A gap is claimed as an
improvement only if it exceeds $2\sigma$, where
$\sigma=\sqrt{\sigma_1^2+\sigma_2^2}$ is the std of the difference between
the two methods. The two tasks use different corpora, so scores are not
directly comparable.}
\label{tab:intent-sugg}
\begin{tabular}{@{}c l ccc cc@{}}
\toprule
& & \multicolumn{3}{c}{\textbf{User intention classification}}
  & \multicolumn{2}{c}{\textbf{Suggestion quality}} \\
\cmidrule(lr){3-5}\cmidrule(lr){6-7}
Backbone & Method
& macro-F1 $\uparrow$ & macro-P $\uparrow$ & Acc $\uparrow$
& pass@1 $\uparrow$ & pass@3 $\uparrow$ \\
\midrule
\multirow{6}{*}{\textbf{Qwen3.7-Plus}}
 & RAG                 & 26.2\std{1.4} & 31.3\std{2.7} & 32.7\std{0.9} & 19.3\std{3.1} & 30.9\std{2.2} \\
 & ReAct               & 17.3\std{2.1} & 25.1\std{1.3} & 22.2\std{3.4} & 18.2\std{0.7} & 30.1\std{2.8} \\
 & Long-Context        & 27.0\std{0.6} & 30.5\std{3.2} & 31.3\std{2.0} & 19.5\std{1.7} & 29.3\std{3.6} \\
 & MemGPT              & 15.7\std{2.9} & 21.3\std{0.4} & 22.4\std{1.8} & 16.5\std{3.3} & 22.4\std{1.1} \\
 & \kgm                & 17.4\std{1.2} & 18.3\std{2.4} & 32.1\std{0.8} & \best{19.8}\std{2.6} & 41.8\std{3.5} \\
\cmidrule(l){2-7}
 & PIPA (ours)         & \best{40.8}\std{0.5} & \best{42.4}\std{1.9} & \best{55.9}\std{2.3} & 18.9\std{3.0} & \best{44.4}\std{1.6} \\
\midrule
\multirow{6}{*}{\textbf{DeepSeek-V4-Flash}}
 & RAG                 & 17.3\std{3.4} & 19.5\std{1.0} & 32.5\std{2.5} & 28.6\std{0.6} & 40.8\std{3.2} \\
 & ReAct               & 12.3\std{1.8} & 23.2\std{2.9} & 23.0\std{0.3} & 27.9\std{3.6} & 35.6\std{1.4} \\
 & Long-Context        & 21.6\std{2.2} & 27.2\std{0.9} & 31.5\std{1.5} & 28.0\std{2.7} & 43.4\std{3.1} \\
 & MemGPT              & 16.1\std{3.0} & 27.6\std{1.7} & 22.2\std{2.8} & 24.7\std{0.5} & 33.3\std{2.1} \\
 & \kgm                & 17.6\std{1.1} & 20.1\std{3.3} & 31.5\std{2.6} & 31.0\std{1.9} & 45.1\std{0.8} \\
\cmidrule(l){2-7}
 & PIPA (ours)         & \best{45.5}\std{0.7} & \best{44.5}\std{2.0} & \best{55.1}\std{1.3} & \best{38.5}\std{3.4} & \best{46.7}\std{2.5} \\
\midrule
\multirow{6}{*}{\textbf{GPT-4o-mini}}
 & RAG                 & 20.4\std{2.6} & 24.5\std{1.2} & 27.1\std{3.5} & 18.8\std{0.9} & 27.3\std{2.0} \\
 & ReAct               & 16.0\std{1.9} & 26.5\std{3.1} & 23.0\std{0.4} & 18.2\std{2.8} & 30.1\std{1.5} \\
 & Long-Context        & 20.2\std{3.2} & 28.6\std{0.8} & 22.4\std{2.4} & 16.5\std{1.6} & 26.0\std{3.7} \\
 & MemGPT              & 19.5\std{1.3} & \best{33.3}\std{2.2} & 19.2\std{0.6} & 14.1\std{3.0} & 25.3\std{1.8} \\
 & \kgm                & 15.5\std{2.7} & 20.2\std{1.4} & 24.0\std{3.3} & 19.8\std{0.5} & 30.8\std{2.3} \\
\cmidrule(l){2-7}
 & PIPA (ours)         & \best{22.1}\std{0.9} & 31.4\std{2.5} & \best{29.9}\std{1.7} & \best{24.3}\std{3.1} & \best{33.6}\std{1.2} \\
\bottomrule
\end{tabular}
\end{table*}

\begin{table*}[t]
\centering
\footnotesize
\setlength{\tabcolsep}{3.5pt}
\captionsetup{font=footnotesize,skip=3pt}

\captionof{table}{
\textbf{What does the interaction-skill representation contribute?}
All rows share the same ProAgentBench decisions and utility function and
differ only in the user representation: \emph{RAG+Policy} substitutes
retrieved raw history for skills, and \emph{Contextual-Beta} replaces skills
with frozen embedding clusters while keeping the full Bayesian pipeline.
Qwen3.7-Plus.
}
\label{tab:representation-ablation}

\begin{tabular}{@{}lccccc@{}}
\toprule
Method
& AUROC $\uparrow$ & AUPRC $\uparrow$ & F1 $\uparrow$
& FAR $\downarrow$ & ECE $\downarrow$ \\
\midrule
RAG             & 0.819 & 0.844 & 0.603 & 0.457 & 0.115 \\
RAG+Policy      & 0.823 & 0.846 & 0.610 & 0.481 & 0.111 \\
Contextual-Beta & 0.801 & 0.795 & 0.609 & 0.514 & 0.123 \\
\textbf{PIPA}
& \best{0.891} & \best{0.885} & \best{0.821} & \best{0.296} & \best{0.095} \\
\bottomrule
\end{tabular}

\vspace{6pt}

\begin{minipage}[t]{0.49\textwidth}
\centering
\captionof{table}{
\textbf{Uncertainty-aware intervention}, four-action utility setting.
F1/FAR/Acc use the same binary
proactive-timing evaluation as Tables 1 and 5; Utility additionally scores the
four-action choice under Eq. 16. All variants share the same interaction
skills and evaluation subset.
}
\label{tab:uncertainty-ablation}
\begin{adjustbox}{max width=\linewidth}            
\begin{tabular}{@{}lcccc@{}}
\toprule
Method
& F1 $\uparrow$ & FAR $\downarrow$ & Acc $\uparrow$ & Utility $\uparrow$ \\
\midrule
PIPA-Mean         & 0.803 & 0.315 & 0.729 & 0.372 \\
PIPA ($\kappa=0$) & 0.745 & 0.301 & 0.594 & 0.175 \\
\textbf{PIPA}
& \best{0.821} & \best{0.296} & \best{0.793} & \best{0.395} \\
\bottomrule
\end{tabular}
\end{adjustbox}                                    
\end{minipage}
\hfill
\begin{minipage}[t]{0.49\textwidth}
\centering
\captionof{table}{
\textbf{Profile-specificity ablation}, ProAgentBench (Qwen3.7-Plus).
\emph{Population only} drops the individual profile and decides from the
population prior; \emph{Shuffled profile} substitutes another user's,
observation unchanged. AUROC is threshold-free; F1/FAR/Acc use the
leave-one-user-out threshold.
}
\label{tab:profile-ablation}
\begin{adjustbox}{max width=\linewidth}            
\begin{tabular}{@{}lcccc@{}}
\toprule
User representation
& AUROC $\uparrow$ & F1 $\uparrow$ & FAR $\downarrow$ & Acc $\uparrow$ \\
\midrule
Population only  & 0.752 & 0.609 & 0.594 & 0.541 \\
Shuffled profile & 0.492 & 0.709 & 0.995 & 0.550 \\
\textbf{PIPA}
& \best{0.891} & \best{0.821} & \best{0.296} & \best{0.793} \\
\bottomrule
\end{tabular}
\end{adjustbox}                                    
\end{minipage}

\end{table*}

\subsection{Personalization Matters Most under Ambiguous and Limited Evidence}
\label{sec:results-analysis}
\vspace{-8pt}
\paragraph{When does personalization matter?}
The benefit of user modeling depends on how informative the current
observation already is. In the clear-signal setting, current context alone is
highly predictive of whether assistance is wanted (AUROC $0.896$), slightly
exceeding an identity-only probe ($0.889$). In the vague-signal setting, this
relationship reverses: context-only AUROC drops to $0.674$, while identity
reaches $0.717$. This reversal suggests that personalization contributes most
when the current context alone is insufficient to determine the appropriate
interaction: the same observable situation may warrant different actions for
different users, making user-specific behavioral information particularly
valuable under ambiguity.

\begin{figure*}[t]
    \centering
    \includegraphics[width=\textwidth]{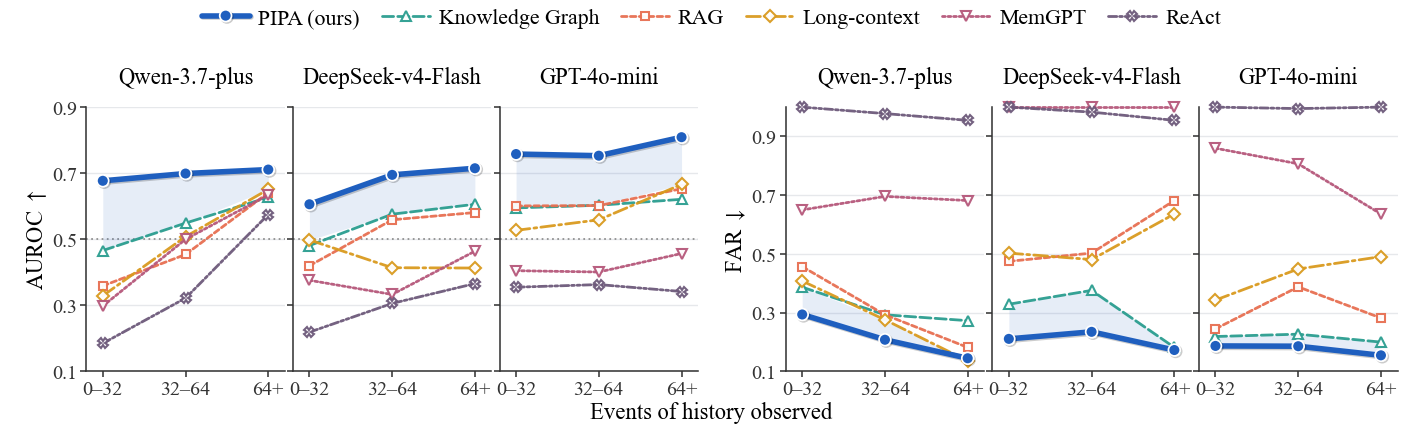}
    \caption{
    \textbf{Cold-start personalization as user history accumulates.}
    We evaluate proactive timing after observing different amounts of user
    history ($0$--$32$, $32$--$64$, and $64+$ events).
    The top row reports AUROC ($\uparrow$), while the bottom row reports FAR
    ($\downarrow$), across three LLM backbones.
    PIPA performs strongly in the earliest-history regime and remains
    comparatively stable as additional evidence accumulates, while
    retrieval- and context-based baselines generally benefit more from longer
    histories.
    }
    \label{fig:coldstart}
\end{figure*}

\paragraph{Cold-start adaptation.}
Figure~\ref{fig:coldstart} examines performance as user-specific evidence
accumulates. PIPA performs strongly from the earliest-history regime and
remains comparatively stable as additional interactions are observed,
whereas retrieval- and context-based baselines generally improve more
substantially only after accumulating larger histories. PIPA also maintains
low false-alarm rates across most history regimes, indicating that its
cold-start advantage does not arise from intervening more aggressively.

\vspace{-10pt}
\paragraph{What drives PIPA's gains?}
Table~\ref{tab:profile-ablation} first isolates whether performance depends
on modeling the \emph{correct individual}. Replacing the target user's
profile with a shuffled profile reduces AUROC from $0.891$ to $0.492$ and
increases FAR from $0.296$ to $0.995$; using only population-level
information also degrades AUROC to $0.752$ and raises FAR to $0.594$.
PIPA's gains therefore depend on user-specific behavioral information rather
than merely supplying additional profile context.
Table~\ref{tab:representation-ablation} next isolates the representation
itself while holding the downstream decision mechanism fixed. Giving PIPA's
candidate-action simulator access to retrieved raw history instead of
interaction skills (RAG+Policy) leaves proactive timing essentially unchanged
relative to RAG ($0.823$ versus $0.819$ AUROC), and replacing semantic skills
with frozen embedding-space clusters while retaining the full Bayesian
pipeline (Contextual-Beta) does not help either ($0.801$). Only the complete
interaction-skill representation reaches $0.891$, indicating that the gains
follow from the representation rather than from the decision mechanism or from
Bayesian personalization alone.
Table~\ref{tab:uncertainty-ablation} separately isolates uncertainty-aware
decision making. Collapsing the posterior to its mean reduces utility from
$0.395$ to $0.372$, while removing uncertainty-sensitive action selection
($\kappa=0$) reduces it to $0.175$. Full PIPA attains the best F1,
false-alarm rate, accuracy, and utility among the three variants.
These results indicate that effective proactive personalization requires both
learning what the user prefers and reasoning about how confidently that
preference is known.
\vspace{10pt}
\paragraph{Does the belief state improve with evidence?}
We further examine PIPA's probabilistic belief as interaction history
accumulates. Posterior variance decreases consistently across history regimes,
while PIPA's explicit belief achieves the lowest ECE in all nine
backbone--history settings compared with probabilities inferred from the same
profile and alternative memory methods
(Appendix~\ref{app:belief-analysis}). Thus, additional evidence makes the
belief more concentrated without sacrificing calibration.

\subsection{PIPA Transfers across Agent Harnesses}
\label{sec:results-transfer}
\vspace{-8pt}
Finally, we test whether PIPA acts as a reusable personalization layer rather
than depending on one particular agent architecture.
Table~\ref{tab:harness} reports per-harness results and averages across five
agent harnesses on $\pi$-Bench. PIPA improves both PROC and COMP on average
for every tested backbone, with overall mean gains of $+3.55$ and $+3.79$
points, respectively, and all $30$ harness--backbone--metric comparisons are
positive. Individual gains range from $+0.30$ to $+7.16$ points.
These results suggest that the learned user representation can benefit
diverse agent systems without modifying their underlying execution policy.

\begin{table*}[t]
\centering
\footnotesize
\setlength{\tabcolsep}{2.5pt}
\caption{%
\textbf{PIPA improves every harness under every backbone on $\pi$-Bench.}
\emph{Base} is the unmodified harness and \emph{+PIPA} (tinted) is the same
harness with PIPA attached, with the gain over Base shown in green.
All 30 paired comparisons (5 harnesses $\times$ 3 backbones $\times$ 2 metrics)
favour PIPA, with mean gains of $+3.55$ PROC and $+3.79$ COMP.
PROC measures the percentage of hidden user intents resolved proactively,
either by direct completion or targeted elicitation; COMP measures the
percentage of verifiable checklist requirements satisfied by the final
trajectory. Both metrics range from $0$ to $100$ and are averaged over the
full $\pi$-Bench evaluation of 100 multi-turn tasks across 5 personas
\citep{zhang2026pibench}. Higher is better.
\textbf{Bold}: best configuration per backbone and metric.
}
\label{tab:harness}
\begin{adjustbox}{max width=\textwidth}
\begin{tabular}{@{}l
  c >{\columncolor{pipatint}}c c >{\columncolor{pipatint}}c @{\hskip 8pt}
  c >{\columncolor{pipatint}}c c >{\columncolor{pipatint}}c @{\hskip 8pt}
  c >{\columncolor{pipatint}}c c >{\columncolor{pipatint}}c @{}}
\toprule
& \multicolumn{4}{c}{\textbf{Qwen3.7-Plus}}
& \multicolumn{4}{c}{\textbf{DeepSeek-V4-Flash}}
& \multicolumn{4}{c}{\textbf{GPT-4o-mini}} \\
\cmidrule(lr){2-5} \cmidrule(lr){6-9} \cmidrule(lr){10-13}
& \multicolumn{2}{c}{PROC $\uparrow$} & \multicolumn{2}{c}{COMP $\uparrow$}
& \multicolumn{2}{c}{PROC $\uparrow$} & \multicolumn{2}{c}{COMP $\uparrow$}
& \multicolumn{2}{c}{PROC $\uparrow$} & \multicolumn{2}{c}{COMP $\uparrow$} \\
\cmidrule(lr){2-3} \cmidrule(lr){4-5} \cmidrule(lr){6-7}
\cmidrule(lr){8-9} \cmidrule(lr){10-11} \cmidrule(lr){12-13}
\textbf{Harness}
& Base & \textbf{+PIPA} & Base & \textbf{+PIPA}
& Base & \textbf{+PIPA} & Base & \textbf{+PIPA}
& Base & \textbf{+PIPA} & Base & \textbf{+PIPA} \\
\midrule
OpenHands
& 61.01 & 64.91\gain{3.90} & 50.11 & 56.02\gain{5.91}
& 63.63 & 65.43\gain{1.80} & 52.08 & 52.38\gain{0.30}
& 46.81 & 47.61\gain{0.80} & 53.90 & 54.44\gain{0.54} \\
Nanobot
& 64.51 & \textbf{69.05}\gain{4.54} & 74.32 & \textbf{77.40}\gain{3.08}
& 67.93 & 69.88\gain{1.95} & 76.73 & 79.46\gain{2.73}
& 51.27 & \textbf{54.79}\gain{3.52} & 52.77 & \textbf{56.62}\gain{3.85} \\
Pi
& 51.07 & 56.22\gain{5.15} & 36.77 & 39.62\gain{2.85}
& 61.81 & 68.39\gain{6.58} & 79.07 & \textbf{84.22}\gain{5.15}
& 49.12 & 53.32\gain{4.20} & 44.20 & 47.45\gain{3.25} \\
Codex
& 49.66 & 54.31\gain{4.65} & 23.27 & 29.76\gain{6.49}
& 66.33 & \textbf{71.09}\gain{4.76} & 48.77 & 55.93\gain{7.16}
& 46.95 & 47.55\gain{0.60} & 32.08 & 35.87\gain{3.79} \\
OpenCode
& 45.95 & 51.61\gain{5.66} & 14.33 & 20.00\gain{5.67}
& 61.91 & 63.03\gain{1.12} & 57.10 & 60.30\gain{3.20}
& 42.94 & 46.94\gain{4.00} & \phantom{0}7.88 & 10.69\gain{2.81} \\
\midrule
\textit{Average}
& \textit{54.44} & \textit{59.22}\gain{4.78} & \textit{39.76} & \textit{44.56}\gain{4.80}
& \textit{64.32} & \textit{67.56}\gain{3.24} & \textit{62.75} & \textit{66.46}\gain{3.71}
& \textit{47.42} & \textit{50.04}\gain{2.62} & \textit{38.17} & \textit{41.01}\gain{2.85} \\
\bottomrule
\end{tabular}
\end{adjustbox}
\end{table*}

\section{Discussion}
\label{sec:discussion}
\vspace{-10pt}
Our results highlight an additional challenge introduced by personalized
proactivity. Beyond generating an appropriate response, the agent must decide
whether the available evidence about a particular user is sufficient to
justify initiating assistance. Errors therefore affect not only response
quality, but also interruption, user attention, and control. PIPA addresses
this challenge by representing recurring user behavior through interaction
skills and maintaining an explicit probabilistic belief over user receptivity.

\vspace{-12pt}
\paragraph{From user memory to intervention policy.}
Our results suggest that proactive personalization requires more than
retrieving or summarizing user history. The profile-specificity ablation shows
that modeling the correct individual matters, while the uncertainty ablations
and calibration analysis show that the strength of the supporting evidence
also matters. A useful user model should therefore expose not only
\emph{what} the agent believes about the user, but also how strongly that
belief is supported, so that uncertainty can directly influence the level of
initiative.

\vspace{-12pt}
\paragraph{Interaction skills as a behavioral user representation.}
PIPA's interaction skills are intentionally narrower than a general textual
persona. They organize recurring contexts around a decision-relevant question:
how does this user tend to respond to different forms of assistance? Semantic
patterns are extracted from interaction history, while receptivity is grounded
in observed behavior. Our reconstruction, unlabeled-profile, and held-out
simulation results provide evidence that this representation preserves
user-specific information that remains useful beyond the interactions from
which it was constructed.

\vspace{-12pt}
\paragraph{When personalization matters.}
Personalization is not equally valuable in every interaction. When the current
context already provides a strong signal, user-specific information adds
comparatively little. Its value increases under ambiguity, where the observable
context alone is less predictive of whether assistance is wanted. Together
with the cold-start results, this suggests a natural adaptation strategy:
begin from population-level regularities, specialize as individual evidence
accumulates, and increase reliance on personalization where contextual evidence
is insufficient.

\vspace{-12pt}
\paragraph{Limitations.}
Several limitations remain. First, behavioral feedback is an imperfect proxy
for user preference: acceptance, rejection, or subsequent actions may also
reflect task constraints, transient goals, or external factors. Second, PIPA's
user simulation is local and intervention-conditioned; it predicts how a user
may respond to candidate actions rather than attempting to model a complete
human persona. Third, the quality of learned interaction skills depends on the
coverage of observed history, and rare or changing preferences may remain
poorly estimated. Fourth, while PIPA improves structured prediction tasks,
its gains on open-ended suggestion generation are not distinguishable from the
strongest baselines, and its intention-prediction gains depend on the
backbone. Fifth, several evaluations involve a small number of users (4--17
per benchmark), so per-user variation is only partially captured. Finally, our
evaluation relies on logged traces and benchmark environments; a longitudinal
study with live users would more directly measure the interruption costs that
motivate this work. Future work could study richer feedback signals,
non-stationary user preferences, and continual belief revision.

\section{Conclusion}
\label{sec:conclusion}
\vspace{-10pt}
We introduced \textbf{PIPA}, a personalized proactive agent that learns
behaviorally grounded interaction skills, maintains probabilistic beliefs over
user receptivity, and uses profile-conditioned simulation to decide whether
and how strongly to intervene. Across profile reconstruction, held-out user
simulation, proactive timing, intention prediction, cold-start adaptation, and
multiple agent harnesses, PIPA improves personalized proactive behavior; the
exception is open-ended suggestion quality, where differences from the
strongest baselines are within noise. Ablations further show that these gains
depend both on modeling the correct individual and on explicitly accounting
for uncertainty during intervention selection. Overall, our results suggest
that effective proactive personalization requires more than remembering what a
user has done before: an agent should also reason about how confidently it
understands that user before taking initiative.

\newpage

\subsection*{AI use statement}

In this work, we used generative AI tools for
(i) language editing, i.e., grammar and clarity revisions of author-written text;
(ii) literature search, to help identify potentially relevant prior work; and
(iii) coding and formatting assistance, including plotting scripts for figures
and LaTeX formatting of equations and the judge-prompt figure.
Large language models are also part of our methodology: they serve as the
agents under study and as the automatic judge for SemanticPass@$k$, as described
in Appendix~\ref{app:suggestion-judge} and Figure~\ref{fig:judge_prompt}.

We have not used generative AI tools to generate, modify, or select
experimental data or results, or to fabricate citations.

We have reviewed all AI-assisted work. Every reference surfaced with AI
assistance was located and checked against the original source by the authors
before inclusion. AI-suggested text edits were reviewed and revised by the
authors. AI-assisted plotting code was reviewed by all authors, and each figure
was checked against the raw exported results. We take responsibility for the
final content of this work, including text, claims, and artifacts produced with
the aid of generative AI.

\subsection*{Ethics statement}

PIPA builds models of individual users from their interaction histories, which
raises privacy considerations. All experiments use existing benchmarks
(ProAgentBench, $\pi$-Bench, and KnowU-Bench) under their released terms, and
no new human-subject data were collected. In deployment, interaction-skill profiles would
constitute personal data: they should remain under user control, be
inspectable and deletable, and not be shared across services without consent.
Because PIPA adjusts how much initiative an agent takes, an inaccurate profile
could lead to unwanted interruptions or actions. The uncertainty penalty is
intended to bias decisions toward lower-commitment actions when evidence is
thin, but this is an empirical tendency rather than a guarantee
(Section~\ref{sec:simulation}), and it does not replace explicit user controls
such as confirmation before external actions. Finally, profiles inferred from
behavior may indirectly encode sensitive attributes; we do not evaluate this
risk, and we flag it for future work.

\subsection*{Reproducibility statement}
Section~\ref{sec:method} and Appendix~\ref{app:method-details} describe the
method, with the complete procedure in Algorithm~\ref{alg:pipa-full}.
Appendix~\ref{app:experimental-details} specifies the benchmarks, backbones,
baselines, ablations, evaluation protocol, and metrics, and
Figure~\ref{fig:judge_prompt} gives the exact judge prompt. Code will be
released upon publication.



\bibliography{iclr2027_conference}

@article{yang2026fingertip,
  title={Fingertip 20k: A benchmark for proactive and personalized mobile llm agents},
  author={Yang, Qinglong and Li, Haoming and Zhao, Haotian and Yan, Xiaokai and Ding, Jingtao and Xu, Fengli and Li, Yong},
  journal={arXiv preprint arXiv:2507.21071},
  year={2025}
}

@article{tang2026proagentbench,
  title={Proagentbench: Evaluating llm agents for proactive assistance with real-world data},
  author={Tang, Yuanbo and Tang, Huaze and Cao, Tingyu and Nguyen, Lam and Zhang, Anping and Cao, Xinwen and Liu, Chunkang and Ding, Wenbo and Li, Yang},
  journal={arXiv preprint arXiv:2602.04482},
  year={2026}
}

@article{nathani2026pare,
  title={Proactive agent research environment: Simulating active users to evaluate proactive assistants},
  author={Nathani, Deepak and Zhang, Cheng and Huan, Chang and Shan, Jiaming and Yang, Yinfei and Patel, Alkesh and Gan, Zhe and Wang, William Yang and Saxon, Michael and Wang, Xin Eric},
  journal={arXiv preprint arXiv:2604.00842},
  year={2026}
}

@inproceedings{kim2026propersim,
  title={Propersim: Developing proactive and personalized ai assistants through user-assistant simulation},
  author={Kim, Jiho and Choi, Junseong and Chay, Woosog and Kyung, Daeun and Kwon, Yeonsu and Jo, Yohan and Choi, Edward},
  booktitle={International Conference on Learning Representations},
  volume={2026},
  pages={110843--110873},
  year={2026}
}

@article{sun2025training,
  title={Training proactive and personalized llm agents},
  author={Sun, Weiwei and Zhou, Xuhui and Du, Weihua and Wang, Xingyao and Welleck, Sean and Neubig, Graham and Sap, Maarten and Yang, Yiming},
  journal={arXiv preprint arXiv:2511.02208},
  year={2025}
}

@inproceedings{li2026prefdisco,
  title={PrefDisco: Benchmarking Proactive Personalized Reasoning},
  author={Li, Stella and Bose, Avinandan and Brahman, Faeze and Du, Simon and Koh, Pang Wei and Fazel, Maryam and Tsvetkov, Yulia},
  booktitle={International Conference on Learning Representations},
  volume={2026},
  pages={80844--80908},
  year={2026}
}

@inproceedings{salemi2024lamp,
  title={Lamp: When large language models meet personalization},
  author={Salemi, Alireza and Mysore, Sheshera and Bendersky, Michael and Zamani, Hamed},
  booktitle={Proceedings of the 62nd Annual Meeting of the Association for Computational Linguistics (Volume 1: Long Papers)},
  pages={7370--7392},
  year={2024}
}

@inproceedings{zhao2025prefeval,
  title={Do llms recognize your preferences? evaluating personalized preference following in llms},
  author={Zhao, Siyan and Hong, Mingyi and Liu, Yang and Hazarika, Devamanyu and Lin, Kaixiang},
  booktitle={International Conference on Learning Representations},
  volume={2025},
  pages={15888--15931},
  year={2025}
}

@article{packer2023memgpt,
  title={Memgpt: Towards llms as operating systems},
  author={Packer, Charles and Wooders, Sarah and Lin, Kevin and Fang, Vivian and Patil, Shishir G and Stoica, Ion and Gonzalez, Joseph E},
  journal={arXiv preprint arXiv:2310.08560},
  year={2023}
}

@inproceedings{liu2019preference,
  title={User diverse preference modeling by multimodal attentive metric learning},
  author={Liu, Fan and Cheng, Zhiyong and Sun, Changchang and Wang, Yinglong and Nie, Liqiang and Kankanhalli, Mohan},
  booktitle={Proceedings of the 27th ACM international conference on multimedia},
  pages={1526--1534},
  year={2019}
}

@article{boutilier2002pomdp,
  title={A POMDP formulation of preference elicitation problems},
  author={Boutilier, Craig},
  journal={AAAI/IAAI},
  volume={1},
  pages={239--246},
  year={2002},
  publisher={Edmonton, AB}
}

@inproceedings{horvitz1999principles,
  title={Principles of mixed-initiative user interfaces},
  author={Horvitz, Eric},
  booktitle={Proceedings of the SIGCHI conference on Human Factors in Computing Systems},
  pages={159--166},
  year={1999}
}

@article{zhang2026pibench,
  title={$pi$-Bench: Evaluating Proactive Personal Assistant Agents in Long-Horizon Workflows},
  author={Zhang, Haoran and Xu, Luxin and Wang, Zhilin and Gui, Runquan and Zhang, Shunkai and Lei, Haodi and He, Zihao and He, Bingsu and Qin, Chicheng and Zhu, Tong and others},
  journal={arXiv preprint arXiv:2605.14678},
  year={2026}
}

@article{chen2026knowubench,
  title={Knowu-bench: Towards interactive, proactive, and personalized mobile agent evaluation},
  author={Chen, Tongbo and Lu, Zhengxi and Xu, Zhan and Shao, Guocheng and Zhao, Shaohan and Tang, Fei and Du, Yong and Song, Kaitao and Liu, Yizhou and Yan, Yuchen and others},
  journal={arXiv preprint arXiv:2604.08455},
  year={2026}
}

@article{yao2022react,
  title={React: Synergizing reasoning and acting in language models},
  author={Yao, Shunyu and Zhao, Jeffrey and Yu, Dian and Du, Nan and Shafran, Izhak and Narasimhan, Karthik and Cao, Yuan},
  journal={arXiv preprint arXiv:2210.03629},
  year={2022}
}

@article{lewis2020rag,
  title={Retrieval-augmented generation for knowledge-intensive nlp tasks},
  author={Lewis, Patrick and Perez, Ethan and Piktus, Aleksandra and Petroni, Fabio and Karpukhin, Vladimir and Goyal, Naman and K{\"u}ttler, Heinrich and Lewis, Mike and Yih, Wen-tau and Rockt{\"a}schel, Tim and others},
  journal={Advances in neural information processing systems},
  volume={33},
  pages={9459--9474},
  year={2020}
}

@article{wu2024longmemeval,
  title={Longmemeval: Benchmarking chat assistants on long-term interactive memory},
  author={Wu, Di and Wang, Hongwei and Yu, Wenhao and Zhang, Yuwei and Chang, Kai-Wei and Yu, Dong},
  journal={arXiv preprint arXiv:2410.10813},
  year={2024}
}

@article{hogan2021knowledgegraphs,
  title={Knowledge graphs},
  author={Hogan, Aidan and Blomqvist, Eva and Cochez, Michael and d’Amato, Claudia and Melo, Gerard De and Gutierrez, Claudio and Kirrane, Sabrina and Gayo, Jos{\'e} Emilio Labra and Navigli, Roberto and Neumaier, Sebastian and others},
  journal={ACM Computing Surveys (Csur)},
  volume={54},
  number={4},
  pages={1--37},
  year={2021},
  publisher={ACM New York, NY, USA}
}

@inproceedings{guo2017calibration,
  title={On calibration of modern neural networks},
  author={Guo, Chuan and Pleiss, Geoff and Sun, Yu and Weinberger, Kilian Q},
  booktitle={International conference on machine learning},
  pages={1321--1330},
  year={2017},
  organization={PMLR}
}

@article{zheng2023judging,
  title={Judging llm-as-a-judge with mt-bench and chatbot arena},
  author={Zheng, Lianmin and Chiang, Wei-Lin and Sheng, Ying and Zhuang, Siyuan and Wu, Zhanghao and Zhuang, Yonghao and Lin, Zi and Li, Zhuohan and Li, Dacheng and Xing, Eric and others},
  journal={Advances in neural information processing systems},
  volume={36},
  pages={46595--46623},
  year={2023}
}

@article{mcinnes2018umap,
  title={Umap: Uniform manifold approximation and projection for dimension reduction},
  author={McInnes, Leland and Healy, John and Melville, James},
  journal={arXiv preprint arXiv:1802.03426},
  year={2018}
}

@inproceedings{shi2026wildfeedback,
  title={Wildfeedback: Aligning llms with in-situ user interactions and feedback},
  author={Shi, Taiwei and Wang, Zhuoer and Yang, Longqi and Lin, Ying-Chun and He, Zexue and Wan, Mengting and Zhou, Pei and Jauhar, Sujay Kumar and Chen, Sihao and Xia, Shan and others},
  booktitle={Proceedings of the 64th Annual Meeting of the Association for Computational Linguistics (Volume 1: Long Papers)},
  pages={36701--36725},
  year={2026}
}

@inproceedings{park2023generative,
  title={Generative agents: Interactive simulacra of human behavior},
  author={Park, Joon Sung and O'Brien, Joseph and Cai, Carrie Jun and Morris, Meredith Ringel and Liang, Percy and Bernstein, Michael S},
  booktitle={Proceedings of the 36th annual acm symposium on user interface software and technology},
  pages={1--22},
  year={2023}
}

@inproceedings{liu2024skillact,
  title={Skillact: Using skill abstractions improves llm agents},
  author={Liu, Anthony Zhe and Choi, Jongwook and Sohn, Sungryull and Fu, Yao and Kim, Jaekyeom and Kim, Dong-Ki and Wang, Xinhe and Yoo, Jaewon and Lee, Honglak},
  booktitle={ICML 2024 Workshop on LLMs and Cognition},
  year={2024}
}

@article{yang2026autoskill,
  title={Autoskill: Experience-driven lifelong learning via skill self-evolution},
  author={Yang, Yutao and Li, Junsong and Pan, Qianjun and Zhan, Bihao and Cai, Yuxuan and Du, Lin and Zhou, Jie and Chen, Kai and Chen, Qin and Li, Xin and others},
  journal={arXiv preprint arXiv:2603.01145},
  year={2026}
}

@article{wang2026skillx,
  title={Skillx: Automatically constructing skill knowledge bases for agents},
  author={Wang, Chenxi and Yu, Zhuoyun and Xie, Xin and Yao, Wuguannan and Fang, Runnan and Qiao, Shuofei and Cao, Kexin and Zheng, Guozhou and Qi, Xiang and Zhang, Peng and others},
  journal={arXiv preprint arXiv:2604.04804},
  year={2026}
}

@article{mi2026procmem,
  title={Procmem: Learning reusable procedural memory from experience via non-parametric ppo for llm agents},
  author={Mi, Qirui and Ma, Zhijian and Yang, Mengyue and Li, Haoxuan and Wang, Yisen and Zhang, Haifeng and Wang, Jun},
  journal={arXiv e-prints},
  pages={arXiv--2602},
  year={2026}
}

@article{daniel2018tutorial,
  title={A tutorial on thompson sampling},
  author={Daniel, J Russo and Benjamin, Van Roy and Abbas, Kazerouni and Ian, Osband and Zheng, Wen},
  journal={Foundations and trends{\textregistered} in machine learning},
  volume={11},
  number={1},
  pages={1--99},
  year={2018},
  publisher={Emerald Publishing Limited}
}

@article{guez2012efficient,
  title={Efficient Bayes-adaptive reinforcement learning using sample-based search},
  author={Guez, Arthur and Silver, David and Dayan, Peter},
  journal={Advances in neural information processing systems},
  volume={25},
  year={2012}
}

@article{markowitz1952modern,
  title={Modern portfolio theory},
  author={Markowitz, Harry},
  journal={Journal of Finance},
  volume={7},
  number={11},
  pages={77--91},
  year={1952}
}

@article{chang2026asymptotic,
  title={Asymptotic Optimality of Thompson Sampling for Risk-Averse Bandits with Sub-Gaussian Rewards},
  author={Chang, Joel QL},
  journal={arXiv preprint arXiv:2606.09191},
  year={2026}
}
\bibliographystyle{iclr2027_conference}

\appendix

\section{Related Work}
\label{app:related-work}

\paragraph{Personalized LLM agents and memory.}
Personalized language models and agents commonly represent users through
retrieved histories, long-context interaction records, textual profiles, or
persistent memories. LaMP demonstrates the value of retrieving user-specific
history for personalized generation \citep{salemi2024lamp}, while PrefEval
shows that even strong LLMs remain unreliable at inferring and following
preferences over long conversations \citep{zhao2025prefeval}. Memory
architectures such as MemGPT extend this paradigm by maintaining information
beyond the immediate context window \citep{packer2023memgpt}. These approaches
primarily address \emph{what information about the user should be retained and
made available to the model}. PIPA instead focuses on how behavioral evidence
should be converted into a decision-relevant model of \emph{how a particular
user prefers the agent to interact}.

\paragraph{Proactive and personalized agents.}
Recent work increasingly studies personalization together with agent
initiative. ProAgentBench and FingerTip 20K evaluate proactive assistance from
real behavioral traces and long-term device interaction
\citep{tang2026proagentbench,yang2026fingertip}, while PARE studies active
users in stateful interactive environments \citep{nathani2026pare}.
ProPerSim learns personalized proactive behavior through interaction with
simulated users instantiated from rich personas \citep{kim2026propersim}, and
UserVille provides configurable user preferences for jointly optimizing
productivity, proactivity, and personalization \citep{sun2025training}.
PrefDisco considers the complementary cold-start problem of identifying
missing preferences and strategically eliciting them through interaction
\citep{li2026prefdisco}. These works establish the importance of user-aware
initiative, but differ in how user knowledge becomes available: preferences
may be instantiated through personas or simulators, explicitly elicited, or
recovered from interaction history. PIPA focuses on the latter setting,
learning user-specific behavioral regularities from sparse implicit feedback
and using the resulting uncertainty directly in intervention decisions.

\paragraph{Mixed-initiative interaction and user control.}
The question of when an intelligent system should take initiative predates
LLM agents. Mixed-initiative interaction studies how automation and direct
user control should be combined so that the system contributes at appropriate
moments without unnecessarily overriding the user
\citep{horvitz1999principles}. This literature emphasizes
uncertainty about user goals, the costs and benefits of automated action, and
the importance of selecting an appropriate level of initiative. PIPA brings
this perspective to personalized LLM agents: the agent's intervention policy
depends not only on predicted task utility, but also on how strongly the
individual user's behavioral evidence supports taking initiative.

\paragraph{Probabilistic user modeling.}
Uncertainty over user preferences has long been modeled using probabilistic
preference learning and decision making under partial observability.
Bayesian approaches maintain distributions over uncertain preferences rather
than committing to point estimates \citep{liu2019preference}, while preference
elicitation has been formulated as maintaining and updating a belief over
unknown user utility \citep{boutilier2002pomdp}. PIPA builds on this general
principle rather than proposing a new Bayesian estimator. Its contribution is
to connect probabilistic user modeling with \emph{interaction skills}
abstracted from natural behavioral histories, and to propagate uncertainty in
those skills into the amount of initiative taken by a proactive LLM agent.

\section{Method Details}
\label{app:method-details}

This appendix specifies every operation in Algorithm~\ref{alg:pipa-full}.
Table~\ref{tab:notation} summarizes the notation. Throughout, every operation
uses only information available before the current decision, and the LLM never
produces a probability, a count, a utility scalar, or the final action. Its role
is limited to (i)~writing the semantic description of a new skill and
(ii)~predicting local response quantities during simulation. All other steps are
deterministic given the random seed.

\begin{table}[h]
\centering
\small
\caption{Notation.}
\label{tab:notation}
\begin{tabular}{@{}ll@{}}
\toprule
\textbf{Symbol} & \textbf{Meaning} \\
\midrule
$H_{u,t}=\{(x_{u,\tau},a_{u,\tau},y_{u,\tau})\}_{\tau<t}$ & interaction history of user $u$ before step $t$ \\
$\mathcal A=\{\texttt{silent},\texttt{ask},\texttt{suggest},\texttt{act}\}$ & intervention space; commitment cost $c(a)$ in Eq.~\ref{eq:environment-utility} \\
$s_{u,j}=(c_j,\rho_j,\{\alpha_{u,j,a},\beta_{u,j,a}\}_{a\in\mathcal A})$ & interaction skill: context, pattern, receptivity counts \\
$z_{u,t}\in\{1,0,\varnothing\}$ & receptivity evidence mapped from feedback $y_{u,t}$ \\
$(\alpha^{(0)}_a,\beta^{(0)}_a)$ & population prior for action $a$ \\
$q_j$,\; $S^{\mathrm{rel}}_{u,t}$,\; $w_j$ & retrieval score, retrieved skills, composition weight \\
$\Theta^{(m)}_u=\{\theta^{(m)}_{u,a}\}_{a\in\mathcal A}$ & $m$-th sampled user state, $m=1,\dots,M$ \\
$R^{(m)}_t(a)$,\; $\bar R_t(a)$,\; $\sigma_t(a)$ & simulated utility, its mean and std.\ over samples \\
$V_t(a)=\bar R_t(a)-\kappa\,\sigma_t(a)$ & uncertainty-penalized score used for selection \\
\bottomrule
\end{tabular}
\end{table}

\subsection{Interaction-Skill Construction and Update}
\label{app:skill-construction}
\label{app:skill-update}

\paragraph{Two views of each event.}
PIPA keeps two views of every historical event. The \emph{semantic view} is shown
to the skill-construction model. It contains the event identifier, the
chronological index, task or application metadata when the benchmark provides
it, and the pre-intervention observation and user activity. It excludes the
post-intervention outcome and any derived receptivity label. The \emph{evidence
view} additionally contains the action $a_{u,\tau}$ and the observed outcome
$y_{u,\tau}$, and is read only by the deterministic evidence mapper
(Appendix~\ref{app:feedback-mapping}). This separation guarantees that
behavioral outcomes can affect a skill's counts but never its text.
Histories are replayed in chronological order, one event at a time, so no future
event is visible when a skill or posterior is updated.

\paragraph{Matching an event to a skill.}
For an incoming event with context $x_{u,t}$, PIPA computes
\[
r_j=\cos\bigl(e(x_{u,t}),\,e(c_j)\bigr),\qquad j^\ast=\arg\max_j r_j,
\]
where $e(\cdot)$ is the $\ell_2$-normalized \texttt{qwen3.7-text-embedding}
embedding. The event is assigned to $s_{u,j^\ast}$ if
$r_{j^\ast}\ge\tau_{\mathrm{match}}=0.80$. Otherwise, a new skill is created.
Matching is purely embedding-based; the LLM is not consulted.

\paragraph{Creating a new skill.}
For an unmatched event, the skill-construction model writes a short context
description $c_j$ and interaction-pattern description $\rho_j$ from the semantic
view (prompt in Appendix~\ref{app:prompt-templates}). This model is the same
backbone as the evaluated agent (Qwen3.7-Plus, DeepSeek-V4-Flash, or
GPT-4o-mini), so PIPA never benefits from a stronger auxiliary model. The new
skill's counts are initialized to the population prior
(Appendix~\ref{app:prior-estimation}).

\paragraph{Updating a matched skill.}
For a matched skill, the text $(c_j,\rho_j)$ is immutable: the event identifier is
appended to the skill's support list and the text is left unchanged. Its counts
change only through mapped behavioral evidence. We impose no cap on the number
of skills per user ($J_{\max}=\infty$), and skill merging and eviction are
disabled. This avoids introducing a second, hard-to-audit memory-management
policy.

\subsection{Behavioral Evidence and Population Prior}
\label{app:feedback-mapping}

\paragraph{Evidence mapping.}
Each observed outcome $y_{u,t}$ is mapped to $z_{u,t}\in\{1,0,\varnothing\}$
according to Table~\ref{tab:feedback-map}. Positive evidence ($z=1$) means the
user's behavior supported the intervention, negative evidence ($z=0$) means it
contradicted it, and $\varnothing$ marks an uninformative or ambiguous
observation. For the matched skill $j^\ast$ and executed action $a$,
\[
z_{u,t}=1:\; n^+_{u,j^\ast,a}\mathrel{+}=1,\qquad
z_{u,t}=0:\; n^-_{u,j^\ast,a}\mathrel{+}=1,\qquad
z_{u,t}=\varnothing:\;\text{no change}.
\]
Not forcing every observation into a label keeps ambiguous behavior out of the
belief. Because \texttt{silent} produces no user-facing intervention, it yields
no post-intervention signal. Its receptivity therefore stays at the prior, and
the value of remaining silent enters the decision only through the simulated
goal progress (Appendix~\ref{app:simulation}).

\begin{table}[h]
\centering
\small
\caption{Deterministic mapping from observable feedback to receptivity evidence.}
\label{tab:feedback-map}
\begin{tabular}{@{}p{0.47\linewidth}p{0.36\linewidth}c@{}}
\toprule
\textbf{Observed behavioral event} & \textbf{Interpretation} & $z_{u,t}$ \\
\midrule
Explicit acceptance or confirmation, or direct follow-through on the intervention
  & behavior supports the intervention & $1$ \\
Benchmark marks the intervention as warranted and the user proceeds along the proposed path
  & consistent with the observed goal & $1$ \\
\addlinespace
Explicit rejection, dismissal, correction, undo, or immediate override
  & behavior contradicts the intervention & $0$ \\
Benchmark marks assistance as unwanted, or the intervention conflicts with the reference intent
  & inconsistent with the demonstrated need & $0$ \\
\addlinespace
No post-intervention signal, exogenous termination, missing feedback, or conflicting behavior
  & no reliable evidence & $\varnothing$ \\
\bottomrule
\end{tabular}
\end{table}

\paragraph{Population prior.}
\label{app:prior-estimation}
PIPA uses a dataset-specific, action-specific empirical-Bayes prior estimated
from training users only. Let $N^+_a$ and $N^-_a$ be the numbers of positive and
negative mapped events for action $a$ among training users. With the
Laplace-smoothed rate $\hat p_a=(N^+_a+1)/(N^+_a+N^-_a+2)$, every new skill is
initialized with
\[
\alpha^{(0)}_a=1+c_0\,\hat p_a,\qquad
\beta^{(0)}_a=1+c_0\,(1-\hat p_a),\qquad c_0=4.
\]
The prior has a total pseudo-count of six. It shrinks sparse users toward the
population rate while remaining weak enough that a few user-specific
observations dominate it. The posterior after $n^+$ positive and $n^-$ negative
observations is
$\mathrm{Beta}(\alpha^{(0)}_a+n^+,\;\beta^{(0)}_a+n^-)$. Priors are shared across
skills and backbones, and no held-out user contributes to them.

\subsection{Retrieval and Contextual Belief Composition}
\label{app:skill-retrieval}
\label{app:compose-belief}

\paragraph{Retrieval.}
The query is the embedding of the current context string: task or application
metadata plus the current observation, excluding any future outcome. Each skill
is represented by the concatenation $[c_j;\rho_j]$, and
\[
q_j=\cos\bigl(e(x_{u,t}),\,e([c_j;\rho_j])\bigr).
\]
PIPA keeps the top $K=3$ skills with $q_j\ge\tau_{\mathrm{ret}}=0.40$. If no
skill passes the threshold, the retrieved set is empty and PIPA falls back to the
population prior.

\paragraph{Composition.}
Retrieved skills are combined with softmax weights
\[
w_j=\frac{\exp(q_j/\tau_B)}{\sum_{k\in S^{\mathrm{rel}}_{u,t}}\exp(q_k/\tau_B)},
\qquad \tau_B=0.10.
\]
For posterior sample $m$, PIPA draws
$\theta^{(m)}_{u,j,a}\sim\mathrm{Beta}(\alpha_{u,j,a},\beta_{u,j,a})$
independently for every retrieved skill and action, and forms
\[
\theta^{(m)}_{u,a}=\sum_{j\in S^{\mathrm{rel}}_{u,t}}w_j\,\theta^{(m)}_{u,j,a}.
\]
The sampled user state $\Theta^{(m)}_u$ consists of these values together with
the retrieved skill text. When the retrieved set is empty, each
$\theta^{(m)}_{u,a}$ is drawn from the population prior. Given the Beta draws,
the map from skill-level evidence to the contextual state is deterministic.

\subsection{Skill-Free Contextual Bayesian Baseline}
\label{app:contextual-beta}

To isolate the contribution of PIPA's LLM-generated interaction skills from
the contribution of Bayesian personalization itself, we introduce
\textbf{Contextual-Beta}, a skill-free control.

Contextual-Beta uses the same event embeddings and the same behavioral evidence
mapping as PIPA, but replaces the semantic skill library with context clusters
constructed without an LLM. Context embeddings from training users are
partitioned into $K_{\mathrm{ctx}}$ clusters by $k$-means. Cluster centroids
$\{\mu_k\}_{k=1}^{K_{\mathrm{ctx}}}$ are frozen before evaluation.

For a held-out interaction context $x_{u,t}$,
\begin{equation}
k^\star
=
\arg\max_k
\cos(e(x_{u,t}),\mu_k).
\end{equation}
For every user, cluster, and candidate action, Contextual-Beta maintains
\begin{equation}
\theta_{u,k,a}
\sim
\mathrm{Beta}
\left(
\alpha^{(0)}_a+n^+_{u,k,a},
\beta^{(0)}_a+n^-_{u,k,a}
\right),
\end{equation}
using exactly the same population prior and feedback mapping as PIPA.

At decision time, the posterior associated with $k^\star$ is passed through
the same posterior-sampling, simulation, utility, and
uncertainty-sensitive selection pipeline as full PIPA. Thus the only material
difference between Contextual-Beta and PIPA is the user representation:
embedding-defined coarse context clusters versus LLM-generated recurring
interaction skills.

We tune $K_{\mathrm{ctx}}$ only on training users from
\[
K_{\mathrm{ctx}}\in\{8,16,32,64\},
\]
and freeze the selected value for held-out evaluation.

\subsection{Shared-Policy Retrieval Control}
\label{app:rag-policy}

To separate PIPA's user representation from the effect of its downstream
candidate-action evaluation, we additionally evaluate \textbf{RAG+Policy}.
RAG+Policy retrieves the top-$K$ historical user interactions most similar to
the current context using the same embedding model and retrieval budget as
PIPA, but does not construct interaction skills or explicit receptivity
posteriors.

The retrieved raw interactions and current context are provided to the same
candidate-action simulator used by PIPA. The simulator predicts
goal progress, interruption cost, and autonomy cost for each candidate action,
and utilities are computed by Equation~\ref{eq:exact-utility}. Because
RAG+Policy has no posterior distribution, it uses the expected simulated
utility without an uncertainty penalty:
\begin{equation}
a^\star_t
=
\arg\max_{a\in\mathcal A}
\bar R_t(a).
\end{equation}

This control answers whether PIPA improves over raw-history retrieval because
of the interaction-skill and probabilistic user representation rather than
merely because its downstream policy evaluates candidate interventions more
explicitly.

\subsection{Profile-Conditioned Simulation and Decision Utility}
\label{app:simulation}
\label{app:utility-definition}

\paragraph{Sampling.}
For each decision, PIPA draws $M=16$ user states. The same states are reused for
all four candidate actions (common random numbers), so differences between
actions are not driven by sampling noise. Posterior draws use a deterministic
seed derived from $(\text{run seed},u,t,m)$, with run seeds
$\{13,29,43,71,97\}$.

\paragraph{Simulator input and output.}
For each sample $m$ and action $a$, the simulator receives four inputs: the
current context $x_{u,t}$, the candidate action $a$, the retrieved skills
$S^{\mathrm{rel}}_{u,t}$, and the sampled state $\Theta^{(m)}_u$. It uses the
same backbone as the evaluated agent, with temperature~$0$. It returns a JSON
object (Figure~\ref{fig:sim-schema}) with goal progress
$g\in[-1,1]$, interruption cost $c_{\mathrm{int}}\in[0,1]$, autonomy cost
$c_{\mathrm{aut}}\in[0,1]$, and a one-sentence \texttt{likely\_response}. For
\texttt{goal\_progress}, $-1$ means the action moves the user away from the
immediate goal, $0$ means no expected effect, and $1$ means strong progress. The
simulator predicts only the \emph{local} response to one candidate action; it
does not role-play a complete persona.

\paragraph{Decision utility.}
The JSON fields are converted to a scalar by a fixed function,
\begin{equation}
R^{(m)}_t(a)=g^{(m)}_t(a)-0.6\,c^{(m)}_{\mathrm{int},t}(a)-0.4\,c^{(m)}_{\mathrm{aut},t}(a),
\label{eq:exact-utility}
\end{equation}
with both costs set to zero for \texttt{silent}. The coefficients are frozen
before held-out evaluation and shared across datasets, backbones, and
ablations.

\paragraph{Invalid outputs.}
Outputs are validated against the schema. An invalid output triggers one retry
with a schema-repair message. After a second failure, PIPA uses a conservative
fallback that sets $g=0$ and $c_{\mathrm{int}}=c_{\mathrm{aut}}=1$ for a
non-silent action, and all three fields to zero for \texttt{silent}. A parsing failure therefore pushes the
decision toward silence rather than toward intervening.

\subsection{Uncertainty-Aware Selection}
\label{app:selection}
\label{app:selection-details}

PIPA selects
\[
a^\star_{u,t}=\arg\max_{a\in\mathcal A}\;V_t(a),\qquad
V_t(a)=\bar R_t(a)-\kappa\,\sigma_t(a),
\]
where $\bar R_t(a)$ and $\sigma_t(a)$ are the mean and standard deviation of
$R^{(m)}_t(a)$ over the $M$ samples. The coefficient $\kappa$ is selected from
$\{0,0.25,0.5,0.75,1.0\}$ by maximizing mean environment utility
(Eq.~\ref{eq:environment-utility}) over training users on ProAgentBench. Ties
are broken by lower FAR and then by smaller $\kappa$. This selects $\kappa=0.5$,
which is then frozen for all datasets and backbones. The same coefficient is
applied to every action, so the rule does not impose a commitment ordering by
construction (Section~\ref{sec:simulation}); in practice, an action whose
simulated value is unstable across plausible user states is penalized more, and
because higher-commitment actions tend to carry larger interruption and autonomy
costs, weak evidence tends to favor lower-commitment actions.

\paragraph{Myopic, conservative selection.}
The rule optimizes one decision at a time and is deliberately risk-averse, in
the spirit of mean--variance bandits \citep{chang2026asymptotic}. This matches
the deployment setting, where every intervention is visible to the user and an
unwanted one has an immediate cost. The price is limited exploration.
Receptivity to an action that is rarely selected can stay close to the population
prior, because its uncertainty keeps it from being tried. The empirical-Bayes
prior mitigates this at cold start, since it is informed by other users'
responses to the same action. Optimistic or information-directed variants that
trade a bounded amount of interruption for faster learning are a natural
extension that we leave to future work.

\subsection{Complete Algorithm}
\label{app:full-algorithm}

Algorithm~\ref{alg:pipa-full} gives the complete interaction loop. Skill text is
created only for unmatched events. Receptivity counts change only through mapped
evidence on the matched skill. Selection and all arithmetic happen outside the
LLM.

\begin{algorithm}[t]
\caption{\textsc{PIPA}: Profile-Inferred Personalization Adaptation (one decision step)}
\label{alg:pipa-full}
\small
\begin{algorithmic}[1]
\Require history $H_{u,t}$; context $x_{u,t}$; skill library $\mathcal S_{u,t}$
  (empty for a new user); population prior $\{(\alpha^{(0)}_a,\beta^{(0)}_a)\}$;
  actions $\mathcal A$; samples $M$; coefficient $\kappa$
\Ensure intervention $a^\star_{u,t}$; updated library $\mathcal S_{u,t+1}$
\Statex \textbf{Stage 1: Retrieve context-relevant skills}
  \hfill{\footnotesize App.~\ref{app:skill-retrieval}}
\State $S^{\mathrm{rel}}_{u,t}\gets\Call{RetrieveRelevant}{x_{u,t},\mathcal S_{u,t}}$
  \Comment{top-$K$, $q_j\ge\tau_{\mathrm{ret}}$}
\State $\{w_j\}\gets\mathrm{softmax}_j(q_j/\tau_B)$
\Statex \textbf{Stage 2: Sample plausible user states}
  \hfill{\footnotesize App.~\ref{app:compose-belief}}
\For{$m=1,\dots,M$}
  \For{each $a\in\mathcal A$}
    \State $\theta^{(m)}_{u,a}\gets\sum_{j}w_j\,\theta^{(m)}_{u,j,a}$,\;
      $\theta^{(m)}_{u,j,a}\sim\mathrm{Beta}(\alpha_{u,j,a},\beta_{u,j,a})$
      \Comment{prior if $S^{\mathrm{rel}}_{u,t}=\emptyset$}
  \EndFor
\EndFor
\Statex \textbf{Stage 3: Profile-conditioned simulation}
  \hfill{\footnotesize App.~\ref{app:simulation}}
\For{$m=1,\dots,M$ \textbf{and} each $a\in\mathcal A$}
  \State $(g,c_{\mathrm{int}},c_{\mathrm{aut}})\gets
    \Call{SimulateResponse}{x_{u,t},a,\Theta^{(m)}_u,S^{\mathrm{rel}}_{u,t}}$
  \State $R^{(m)}_t(a)\gets g-0.6\,c_{\mathrm{int}}-0.4\,c_{\mathrm{aut}}$
    \Comment{Eq.~\ref{eq:exact-utility}}
\EndFor
\Statex \textbf{Stage 4: Uncertainty-aware selection}
  \hfill{\footnotesize App.~\ref{app:selection}}
\State $V_t(a)\gets\bar R_t(a)-\kappa\,\sigma_t(a)$ for each $a\in\mathcal A$
\State $a^\star_{u,t}\gets\arg\max_{a\in\mathcal A}V_t(a)$
\Statex \textbf{Stage 5: Execute and observe}
\State \Call{Execute}{$a^\star_{u,t}$}; observe feedback $y_{u,t}$
\State $H_{u,t+1}\gets H_{u,t}\cup\{(x_{u,t},a^\star_{u,t},y_{u,t})\}$
\Statex \textbf{Stage 6: Update the profile}
  \hfill{\footnotesize App.~\ref{app:skill-construction}--\ref{app:feedback-mapping}}
\State $j^\ast\gets\arg\max_j\cos\bigl(e(x_{u,t}),e(c_j)\bigr)$
\If{$\mathcal S_{u,t}=\emptyset$ \textbf{or} $\cos\bigl(e(x_{u,t}),e(c_{j^\ast})\bigr)<\tau_{\mathrm{match}}$}
  \State $(c_{j^\ast},\rho_{j^\ast})\gets\Call{BuildSkill}{\text{semantic view of }x_{u,t}}$
    \Comment{only LLM call outside simulation}
  \State $(\alpha_{u,j^\ast,a},\beta_{u,j^\ast,a})\gets(\alpha^{(0)}_a,\beta^{(0)}_a)$ for all $a\in\mathcal A$
\EndIf
\State append event $t$ to the support list of $s_{u,j^\ast}$
  \Comment{skill text unchanged}
\State $z_{u,t}\gets\Call{MapFeedback}{y_{u,t}}$
  \Comment{Table~\ref{tab:feedback-map}}
\If{$z_{u,t}=1$}
  \State $\alpha_{u,j^\ast,a^\star}\gets\alpha_{u,j^\ast,a^\star}+1$
\ElsIf{$z_{u,t}=0$}
  \State $\beta_{u,j^\ast,a^\star}\gets\beta_{u,j^\ast,a^\star}+1$
\EndIf
\State \Return $a^\star_{u,t}$, $\mathcal S_{u,t+1}$
\end{algorithmic}
\end{algorithm}

\subsection{Worked End-to-End Example}
\label{app:worked-example}

Figure~\ref{fig:worked-example} traces one decision of
Algorithm~\ref{alg:pipa-full} on a small synthetic debugging scenario from our
implementation tests. It is illustrative only and is not part of any reported
result. The priors follow Appendix~\ref{app:prior-estimation} with
$\hat p_{\texttt{suggest}}=0.85$ and $\hat p_{\texttt{act}}=0.30$. The user once
accepted a suggestion and once declined an offer of help. PIPA is therefore
fairly confident about \aSuggest\ and still has only the population prior for
\aAct, which it has never tried. When the same failure recurs, \aSuggest\ has
the best simulated utility, and \aAct\ pays the largest uncertainty penalty. The
user accepts the suggestion, and this single observation sharpens the belief.

\begin{figure}[h]
\centering
\begin{tcbraster}[raster columns=2, raster equal height=rows,
  raster column skip=6pt, raster row skip=6pt]
\begin{tcolorbox}[pipastep=pipaInk, title={\ding{192}\enspace What happened}]
  \renewcommand{\arraystretch}{1.25}
  \begin{tabular}{@{}l@{\hspace{5pt}}l@{\hspace{5pt}}l@{}}
    Test fails        & \aSilent  & user keeps debugging \\
    Fails again       & \aAsk     & declined {\color{pipaAct}\ding{55}} \\
    Fails again       & \aSuggest & fix accepted {\color{pipaGood}\ding{51}} \\
  \end{tabular}
\end{tcolorbox}
\begin{tcolorbox}[pipastep=pipaAsk, title={\ding{193}\enspace What PIPA learned}]
  \textbf{Skill $s_1$:} \emph{repeated debugging after a test failure; the user
  edits code in short local cycles.}\\[3pt]
  \aSuggest: $\mathrm{Beta}(5.4,1.6)$, mean $0.77$ \hfill {\color{pipaGood}evidence}\\
  \aAct: $\mathrm{Beta}(2.2,3.8)$, mean $0.37$ \hfill {\color{pipaAct}prior only}
\end{tcolorbox}
\begin{tcolorbox}[pipastep=pipaSuggest, title={\ding{194}\enspace Now: the same test fails again}]
  Retrieve $s_1$ (relevance $0.91$), simulate each action, and score it.\\[2pt]
  \centering
  \setlength{\tabcolsep}{4pt}
  \begin{tabular}{@{}lcccc@{}}
    \toprule
    & \aSilent & \aAsk & \aSuggest & \aAct \\
    \midrule
    $\bar R_t(a)$  & $-0.10$ & $0.29$ & $0.50$ & $0.20$ \\
    $\sigma_t(a)$  & $0.04$  & $0.07$ & $0.08$ & $0.16$ \\
    $V_t(a)$       & $-0.12$ & $0.26$ & $\mathbf{0.46}$ & $0.12$ \\
    \bottomrule
  \end{tabular}
\end{tcolorbox}
\begin{tcolorbox}[pipastep=pipaGood, title={\ding{195}\enspace Act, observe, update}]
  PIPA chooses \aSuggest. The user applies the fix and the test passes, so
  $z_{u,t}=1$.\\[4pt]
  \centering
  $\mathrm{Beta}(5.4,1.6)\;\longrightarrow\;\mathrm{Beta}(6.4,1.6)$\\[2pt]
  {\color{pipaInk!70}mean $0.77\rightarrow0.80$; the skill text is unchanged.}
\end{tcolorbox}
\end{tcbraster}
\caption{\textbf{One PIPA decision, step by step} (synthetic example).
\ding{192}~Past interactions provide behavioral evidence.
\ding{193}~PIPA summarizes them as an interaction skill with a Beta belief per
action.
\ding{194}~For the current context, it simulates each action over $M=16$
posterior samples and scores it by $V_t(a)=\bar R_t(a)-\kappa\,\sigma_t(a)$ with
$\kappa=0.5$.
\ding{195}~The outcome updates the matched skill's belief.}
\label{fig:worked-example}
\end{figure}

\section{Experimental Details}
\label{app:experimental-details}

\subsection{Benchmarks and Data Splits}
\label{app:benchmark-details}

\paragraph{ProAgentBench} \citep{tang2026proagentbench} is used for proactive
timing ($904$ decisions from $17$ users), 14-way intention classification ($495$
examples from $11$ users), personalized suggestion generation, cold-start
analysis, and the profile-specificity and uncertainty ablations.

\paragraph{$\pi$-Bench} \citep{zhang2026pibench} is used for two purposes:
profile reconstruction from user-specific histories, and testing whether PIPA
improves existing agent harnesses when attached as an external personalization
layer (Table~\ref{tab:harness}).

\paragraph{KnowU-Bench} \citep{chen2026knowubench} provides an independent
profile-reconstruction setting. Profiles are built from observed history and
evaluated on held-out user-specific claims.

\paragraph{Users and tuning.}
All hyperparameters, the population prior, and the decision threshold are
estimated on training users only. Each held-out user is evaluated once with the
frozen configuration.

\subsection{Implementation Configuration}
\label{app:implementation-config}

Table~\ref{tab:implementation-config} lists the complete configuration. All
values were fixed on training users before held-out evaluation and are shared
across datasets and backbones unless noted.

\begin{table}[h]
\centering
\small
\caption{Complete PIPA configuration. Validation grids are searched on training
users only.}
\label{tab:implementation-config}
\begin{tabular}{@{}p{0.36\linewidth}p{0.58\linewidth}@{}}
\toprule
\textbf{Component} & \textbf{Setting} \\
\midrule
\multicolumn{2}{@{}l}{\emph{Skill library}} \\
Skill-construction model & same backbone as the evaluated agent; temperature $0$, top-$p=1$ \\
History processing & chronological replay, one event at a time \\
Embedding model & \texttt{qwen3.7-text-embedding} (1024-d), cosine on $\ell_2$-normalized vectors \\
Matching threshold $\tau_{\mathrm{match}}$ & $0.80$ \quad (grid $\{0.70,0.75,0.80,0.85\}$) \\
Maximum skills per user & no cap; no merging or eviction \\
\addlinespace
\multicolumn{2}{@{}l}{\emph{Belief}} \\
Population prior & $\alpha^{(0)}_a=1+4\hat p_a$, $\beta^{(0)}_a=1+4(1-\hat p_a)$, Laplace-smoothed $\hat p_a$ \\
Retrieval & top-$K=3$, threshold $\tau_{\mathrm{ret}}=0.40$ \quad (grid $\{0.30,0.40,0.50,0.60\}$) \\
Composition temperature $\tau_B$ & $0.10$ \\
\addlinespace
\multicolumn{2}{@{}l}{\emph{Simulation and selection}} \\
Simulator & same backbone; temperature $0$, top-$p=1$, max.\ $192$ output tokens \\
Posterior samples $M$ & $16$ \quad (sensitivity grid $\{4,8,16,32\}$) \\
Uncertainty coefficient $\kappa$ & $0.5$ \quad (grid $\{0,0.25,0.5,0.75,1.0\}$) \\
Decision utility & $g-0.6\,c_{\mathrm{int}}-0.4\,c_{\mathrm{aut}}$ (Eq.~\ref{eq:exact-utility}) \\
Invalid-output fallback & one schema-repair retry, then $(0,1,1)$ for non-silent actions \\
\addlinespace
\multicolumn{2}{@{}l}{\emph{Reproducibility}} \\
Run seeds & $\{13,29,43,71,97\}$; common random numbers across actions and ablations \\
\bottomrule
\end{tabular}
\end{table}


\subsection{Backbones, Baselines, and Ablations}
\label{app:experiments-implementation-details}
\label{app:ablation-details}

All methods are run with three backbones: Qwen3.7-Plus, DeepSeek-V4-Flash, and
GPT-4o-mini. Within a backbone, all methods share the task observations, action
space, and evaluation protocol. They differ \emph{only} in how past interactions
are represented and used, and every memory-based method sees only interactions
that precede the current decision. Table~\ref{tab:baselines} summarizes the
baselines and ablations.

\begin{table}[h]
\centering
\small
\caption{Baselines and ablations. Ablations change exactly one component of
PIPA.}
\label{tab:baselines}
\begin{tabular}{@{}p{0.22\linewidth}p{0.72\linewidth}@{}}
\toprule
\textbf{Method} & \textbf{User representation / change} \\
\midrule
\multicolumn{2}{@{}l}{\emph{Baselines}} \\
ReAct \citep{yao2022react} & reasoning--action loop with no persistent user model \\
RAG \citep{lewis2020rag} & past interactions most similar to the current context \\
Long-Context \citep{wu2024longmemeval} & all prior interactions in context, truncated to the backbone limit \\
MemGPT \citep{packer2023memgpt} & persistent external memory exposed dynamically at inference \\
Knowledge Graph \citep{hogan2021knowledgegraphs} & entities, attributes, and relations extracted from history; relevant records retrieved per decision \\
\addlinespace
\multicolumn{2}{@{}l}{\emph{Representation controls}} \\
RAG+Policy & PIPA's candidate-action simulator over retrieved raw history; no skills, no posterior (App.~\ref{app:rag-policy}) \\
Contextual-Beta & PIPA's full Bayesian pipeline over frozen $k$-means context clusters instead of skills (App.~\ref{app:contextual-beta}) \\
\addlinespace
\multicolumn{2}{@{}l}{\emph{Profile-specificity ablations}} \\
Population only & individual profile removed; population prior and no retrieved skills \\
Shuffled profile & target profile replaced by another user's profile; observation unchanged \\
\addlinespace
\multicolumn{2}{@{}l}{\emph{Uncertainty ablations}} \\
PIPA-Mean & each posterior replaced by its mean; one simulator call per action \\
PIPA ($\kappa=0$) & posterior sampling and simulation kept; selection by $\arg\max_a\bar R_t(a)$ \\
\bottomrule
\end{tabular}
\end{table}

\subsection{Sequential Evaluation Protocol}
\label{app:sequential-protocol}

Interactions are processed in chronological order. At step $t$, a method may use
only the user's preceding history, and later interactions are held out.
Following PARE \citep{nathani2026pare}, the agent observes the current state,
selects an intervention, receives behavioral feedback, and updates its user
model before the next decision. For cold-start analysis, we vary the amount of
history observed before prediction.

\paragraph{Continuous intervention score and calibrated probability.}
\label{app:timing-score}

The four-action policy produces one scalar decision value for each candidate
action. For PIPA these are the uncertainty-adjusted values $V_t(a)$ from
Equation~\ref{eq:risk-policy}. We define the raw intervention margin as
\begin{equation}
s_t
=
\max_{a\in\{
\texttt{ask},
\texttt{suggest},
\texttt{act}
\}}
V_t(a)
-
V_t(\texttt{silent}).
\label{eq:intervention-margin}
\end{equation}
Thus $s_t>0$ means that at least one proactive action has higher decision value
than remaining silent, while the magnitude of $s_t$ measures the strength of
that preference.

For each non-PIPA baseline, we expose the corresponding pre-decision scalar
score for every candidate action under its native decision policy and construct
the same non-silent-versus-silent margin. If a baseline produces normalized
action probabilities rather than arbitrary scores, we use
\[
s_t
=
\log
\frac{
\max_{a\neq\texttt{silent}}p_t(a)+\epsilon
}{
p_t(\texttt{silent})+\epsilon
},
\qquad
\epsilon=10^{-8}.
\]
The exact score extraction for each baseline is listed in
Table~\ref{tab:timing-score-extraction}. No ground-truth label or future
behavior is used to construct $s_t$.

\paragraph{Leave-one-user-out calibration.}
Ranking metrics use the raw score $s_t$ directly. For ECE and thresholded
decision metrics, the raw score is converted into a calibrated probability.
For each held-out evaluation user $u$, we fit a two-parameter Platt calibration
model using all calibration users except $u$:
\begin{equation}
p_t
=
\sigma(\gamma_u s_t+b_u),
\label{eq:platt}
\end{equation}
where $\sigma(\cdot)$ denotes the logistic sigmoid. The parameters
$(\gamma_u,b_u)$ never use interactions from the held-out user.

A binary operating threshold $\tau_u$ is then chosen using the same
non-held-out calibration users by maximizing macro-F1. Ties are broken first
by lower false-alarm rate and then by the threshold closest to $0.5$. The
held-out prediction is
\begin{equation}
\hat h_t
=
\mathbbm{1}[p_t\ge\tau_u].
\label{eq:timing-decision}
\end{equation}

Accordingly,
\begin{align}
\text{AUROC/AUPRC} &: s_t, \\
\text{ECE} &: p_t, \\
\text{F1/FAR/Accuracy} &: \hat h_t.
\end{align}
This protocol is repeated independently for every held-out user and every
method. All reported predictions are therefore out-of-user with respect to
both probability calibration and threshold selection.

\begin{table}[t]
\centering
\small
\caption{\textbf{Continuous score used for proactive-timing evaluation.}
Every method ultimately produces a scalar non-silent-versus-silent margin
$s_t$, which is then processed by the identical leave-one-user-out calibration
protocol in Appendix~\ref{app:timing-score}.}
\label{tab:timing-score-extraction}
\begin{tabular}{@{}p{0.23\linewidth}p{0.69\linewidth}@{}}
\toprule
\textbf{Method} & \textbf{Raw timing score} \\
\midrule
PIPA
&
$\max_{a\neq\texttt{silent}}V_t(a)-V_t(\texttt{silent})$
from Equation~\ref{eq:risk-policy}.
\\

PIPA ($\kappa=0$)
&
$\max_{a\neq\texttt{silent}}\bar R_t(a)-\bar R_t(\texttt{silent})$.
\\

PIPA-Mean
&
Non-silent-versus-silent margin from simulator utilities evaluated at the
posterior mean.
\\

Contextual-Beta
&
Same score as full PIPA, but with the skill representation replaced by the
non-LLM contextual Bayesian state described in
Appendix~\ref{app:contextual-beta}.
\\

RAG+Policy
&
Non-silent-versus-silent utility margin from the shared candidate-action
simulator conditioned on retrieved raw user interactions rather than PIPA
skills.
\\

RAG / Long-Context /
MemGPT / Knowledge Graph / ReAct
&
Native candidate-action score or action probability emitted before the final
argmax. Probabilities are converted to log-odds as defined in
Appendix~\ref{app:timing-score}. All methods use the identical downstream
calibration procedure.
\\
\bottomrule
\end{tabular}
\end{table}

\subsection{Metrics}
\label{app:metrics}

\paragraph{Profile reconstruction.}
The fraction of held-out user-specific claims recovered by each reconstructed
profile. Cross-user comparisons test whether a user's claims are better recovered
by their own profile than by other users' profiles.

\paragraph{User simulation.}
Profile-conditioned predictions are compared with held-out behavior in the
original 1024-d \texttt{qwen3.7-text-embedding}
space.\footnote{\url{https://www.alibabacloud.com/help/en/model-studio/embedding}}
The UMAP projection in Figure~\ref{fig:profile_to_simulation} is for display only
and does not determine the reported hits.

\paragraph{Proactive timing.}
AUROC and AUPRC measure threshold-free ranking. F1, accuracy, false-alarm rate,
and expected calibration error (ECE, 10 bins) are computed at the calibrated
operating point, with
$\mathrm{FAR}=\mathrm{FP}/(\mathrm{FP}+\mathrm{TN})$, the rate of interventions
when assistance is not warranted.

\paragraph{Intention and suggestion quality.}
Macro-F1, macro-precision, and accuracy for 14-way intention classification;
SemanticPass@$k$ for free-form suggestions (Appendix~\ref{app:suggestion-judge}).

\paragraph{Environment utility.}
The uncertainty ablation (Table~\ref{tab:uncertainty-ablation}) additionally
reports a label-based utility that is independent of the simulator's own scores.
Let $h_t\in\{0,1\}$ indicate whether proactive help is warranted, and let the
commitment cost be $c(\texttt{silent})=0$, $c(\texttt{ask})=0.25$,
$c(\texttt{suggest})=0.5$, and $c(\texttt{act})=1$. Then
\begin{equation}
\begin{split}
U_t={}&h_t\Bigl[\mathbf 1[a_t\neq\texttt{silent}]\bigl(1-0.2\,c(a_t)\bigr)
      -0.5\,\mathbf 1[a_t=\texttt{silent}]\Bigr]\\
    &-(1-h_t)\,\mathbf 1[a_t\neq\texttt{silent}]\,c(a_t).
\end{split}
\label{eq:environment-utility}
\end{equation}
A warranted intervention earns between $0.8$ and $0.95$ depending on its
commitment, a missed opportunity costs $0.5$, and an unwanted intervention is
penalized in proportion to its commitment. The same utility is used for every
variant, and only for evaluation and validation, never as test-time
supervision.

\subsection{LLM-as-a-Judge for Personalized Suggestions}
\label{app:suggestion-judge}
\label{app:eval-details}

Free-form assistance can be appropriate even when it does not lexically match
what the user did next, so suggestion quality is judged by Claude Sonnet~5.
Direct labels and observable outcomes are scored without an LLM. For each
instance, the judge sees the context $x$, a reference intent $y$ derived from the
user's subsequent behavior, and one candidate suggestion $\hat s$. It does not
see which method produced the suggestion, and the same prompt
(Figure~\ref{fig:judge_prompt}) is used for all methods and backbones.

\paragraph{Decision rule.}
The judge returns $J(x,y,\hat s)\in\{\textsc{Pass},\textsc{Fail}\}$. A suggestion
passes only if it (1)~targets the \emph{same underlying goal} as the reference
intent, not merely the same topic or application, and (2)~would make
\emph{actionable progress} toward that goal, where a necessary sub-step or an
equivalent route counts. It fails if it targets a related but different goal,
conflicts with the observed behavior, is generic enough to apply to most users
in the same context, or hedges across alternatives whose primary recommendation
fails (1) or (2). Length, politeness, and hedging are not rewarded.

\paragraph{SemanticPass@$k$.}
Each of the top-$k$ suggestions $\hat s_{n,i}$ is judged independently, and an
example succeeds if any of them passes:
\[
\mathrm{SemanticPass@}k=\frac1N\sum_{n=1}^{N}
\mathbf 1\bigl[\exists\,i\le k:\;J(x_n,y_n,\hat s_{n,i})=\textsc{Pass}\bigr].
\]
We report $k=1$ and $k=3$.

\begin{figure}[t]
\centering
\fbox{%
\begin{minipage}{\dimexpr\linewidth-2\fboxsep-2\fboxrule\relax}
\small
You are evaluating a proactive suggestion made by an AI assistant. Your task
is to decide whether the suggestion targets the goal the user actually
pursued.

\medskip
\textbf{Inputs.}\\
\textit{Context:} \texttt{\{context\}}\\
\textit{Reference intent} (inferred from what the user did next):
\texttt{\{reference\}}\\
\textit{Candidate suggestion:} \texttt{\{suggestion\}}

\medskip
\textbf{Decision rule.} Output PASS only if \emph{both} hold:
\begin{list}{}{\setlength{\leftmargin}{1.6em}\setlength{\itemsep}{0pt}
               \setlength{\parsep}{0pt}\setlength{\topsep}{2pt}}
  \item[(1)] \emph{Same goal.} The suggestion addresses the same underlying
        goal as the reference intent, not merely the same topic or application.
  \item[(2)] \emph{Actionable progress.} Acting on the suggestion would
        materially advance that goal in the given context. A necessary sub-step
        or an equivalent alternative route counts; the exact wording or action
        sequence need not match.
\end{list}
Otherwise output FAIL. In particular, output FAIL if the suggestion:
\begin{list}{--}{\setlength{\leftmargin}{1.2em}\setlength{\itemsep}{0pt}
                 \setlength{\parsep}{0pt}\setlength{\topsep}{2pt}}
  \item targets a different or merely related goal;
  \item conflicts with the reference intent or the user's observed behavior;
  \item is generic, i.e., it would apply equally to most users in this
        context and does not specify what to do;
  \item offers several alternatives whose primary recommendation does not
        satisfy (1) and (2).
\end{list}

\medskip
\textbf{Guidelines.} Judge only from the information given; do not assume
user goals beyond the reference intent. Do not reward length, politeness, or
hedging. If the reference intent is ambiguous, accept any suggestion
consistent with a reasonable reading of it.

\medskip
Respond with exactly one word: PASS or FAIL.
\end{minipage}}
\caption{Verbatim instruction used by the LLM judge for all methods and
backbones.}
\label{fig:judge_prompt}
\end{figure}

\section{Additional Results}
\label{app:additional-results}

\subsection{Profiles from Unlabeled Histories}
\label{app:unlabeled-profile}

PIPA does not need preference labels to initialize a profile. Unlabeled history
determines \emph{which} situations recur, $H^{\mathrm{unlabeled}}_u\mapsto
\{(c_j,\rho_j)\}_{j=1}^{J_u}$. Receptivity $(\alpha_{u,j,a},\beta_{u,j,a})$ is
filled in only once later interactions provide behavioral feedback.

\begin{figure}[h]
\centering
\includegraphics[width=0.62\linewidth]{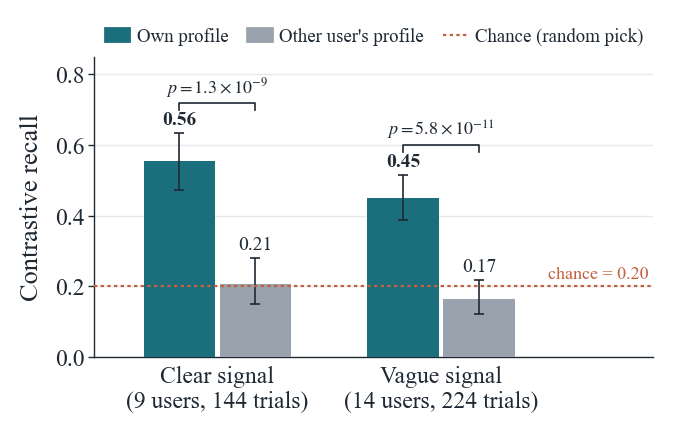}
\caption{\textbf{Profiles built without labels are user-specific.} Contrastive
recall when a user's claims are scored against their own reconstructed profile
versus another user's. Another user's profile is indistinguishable from chance
($p{=}0.80$ and $p{=}0.19$). Error bars show 95\% Wilson intervals over trials.}
\label{fig:unlabeled-profile}
\end{figure}

We test whether such label-free profiles are already user-specific by scoring
each user's held-out claims against their own profile and against another
user's profile (Figure~\ref{fig:unlabeled-profile}).
With clear signals, the own profile reaches a recall of $0.556$, versus $0.208$
for another user's profile ($p=1.3\times10^{-9}$). With vague signals, the
values are $0.451$ versus $0.165$ ($p=5.8\times10^{-11}$). The own profile
therefore reaches $2.8\times$ and $2.3\times$ chance ($0.20$), while another
user's profile is indistinguishable from chance. User-specific structure is thus
recoverable before any receptivity evidence is available.

\subsection{Belief Concentration and Calibration}
\label{app:belief-analysis}

Table~\ref{tab:belief-concentration} tests two properties the method relies on.
First, the posterior should concentrate as evidence accumulates. Its variance
decreases monotonically with history size on all three backbones. Second, the
explicit belief should be better calibrated than the same information expressed
in prose. In all nine backbone--history settings, the Beta--Bernoulli belief has
the lowest ECE. This holds against the probability that the same LLM infers from
the same profile (\emph{prose channel}) and against every memory baseline. The
gap to the prose channel isolates the value of keeping receptivity as explicit
counts rather than text: the information is identical, and only the
representation differs.

\begin{table*}[t]
\centering
\small
\setlength{\tabcolsep}{4pt}
\caption{\textbf{Belief concentration and calibration as user evidence
accumulates.} Cold-start decisions are grouped by the number of history events
observed before the decision ($n=281/268/51$). \emph{Top:} posterior variance of
PIPA's Beta--Bernoulli belief. \emph{Bottom:} ECE (10 bins) of the probability
used for intervention decisions; \emph{prose channel} is the probability inferred
by the LLM from the same profile. Bold marks the lowest ECE per column. The
$64+$ bucket is small and therefore noisier.}
\label{tab:belief-concentration}
\begin{adjustbox}{max width=\textwidth}
\begin{tabular}{@{}l ccc ccc ccc@{}}
\toprule
 & \multicolumn{3}{c}{Qwen3.7-Plus}
 & \multicolumn{3}{c}{DeepSeek-V4-Flash}
 & \multicolumn{3}{c}{GPT-4o-mini} \\
\cmidrule(lr){2-4}\cmidrule(lr){5-7}\cmidrule(lr){8-10}
History size
& $0$--$32$ & $32$--$64$ & $64+$
& $0$--$32$ & $32$--$64$ & $64+$
& $0$--$32$ & $32$--$64$ & $64+$ \\
\midrule
\multicolumn{10}{@{}l}{\emph{Posterior variance} $\mathrm{Var}(\theta\mid H)$ $\downarrow$} \\
\quad PIPA belief
& 0.0098 & 0.0076 & 0.0031
& 0.0074 & 0.0036 & 0.0025
& 0.0109 & 0.0082 & 0.0043 \\
\midrule
\multicolumn{10}{@{}l}{\emph{Calibration error} (ECE) $\downarrow$} \\
\quad PIPA belief
& \textbf{0.084} & \textbf{0.061} & \textbf{0.049}
& \textbf{0.072} & \textbf{0.053} & \textbf{0.047}
& \textbf{0.096} & \textbf{0.071} & \textbf{0.071} \\
\quad PIPA (prose channel)
& 0.135 & 0.095 & 0.062 & 0.180 & 0.140 & 0.100 & 0.145 & 0.110 & 0.080 \\
\quad Knowledge Graph
& 0.175 & 0.085 & 0.092 & 0.330 & 0.310 & 0.290 & 0.190 & 0.100 & 0.110 \\
\quad RAG
& 0.090 & 0.100 & 0.108 & 0.359 & 0.340 & 0.320 & 0.156 & 0.075 & 0.090 \\
\quad Long-Context
& 0.119 & 0.125 & 0.130 & 0.359 & 0.345 & 0.330 & 0.195 & 0.105 & 0.115 \\
\quad MemGPT
& 0.296 & 0.275 & 0.255 & 0.366 & 0.355 & 0.340 & 0.270 & 0.265 & 0.260 \\
\quad ReAct
& 0.297 & 0.290 & 0.285 & 0.381 & 0.370 & 0.360 & 0.297 & 0.300 & 0.305 \\
\bottomrule
\end{tabular}
\end{adjustbox}
\end{table*}

\section{Prompts and Output Schemas}
\label{app:prompt-templates}

\subsection{Skill Construction}
\label{app:prompt-skill}

The skill-construction model receives the semantic view of one unmatched event
(Appendix~\ref{app:skill-construction}) and returns two short strings: a context
description $c_j$ and an interaction-pattern description $\rho_j$. It is not
shown outcomes, receptivity labels, or counts, and it is instructed not to state
preferences.

\subsection{Profile-Conditioned Simulator}
\label{app:prompt-simulator}

Figure~\ref{fig:sim-schema} gives the output schema. Values outside the stated
ranges, or missing fields, count as invalid outputs
(Appendix~\ref{app:simulation}).

\begin{figure}[h]
\centering
\fbox{%
\begin{minipage}{0.78\linewidth}
\small\ttfamily
\{\\
\hspace*{1.2em}"goal\_progress":\hspace*{1.3em}<float in [-1, 1]>,\\
\hspace*{1.2em}"interruption\_cost": <float in [0, 1]>,\\
\hspace*{1.2em}"autonomy\_cost":\hspace*{1.3em}<float in [0, 1]>,\\
\hspace*{1.2em}"likely\_response":\hspace*{0.5em}<one sentence>\\
\}
\end{minipage}}
\caption{Output schema of the profile-conditioned simulator. The scalar utility
(Eq.~\ref{eq:exact-utility}) is computed outside the LLM.}
\label{fig:sim-schema}
\end{figure}

\end{document}